\documentclass[10pt,twocolumn,letterpaper]{article}
\usepackage[pagenumbers]{cvpr}

\usepackage{cuted} %

\usepackage{currfile} %

\usepackage{caption} %

\usepackage{booktabs}
\usepackage{multirow}
\usepackage{graphicx}
\definecolor{cvprblue}{rgb}{0.21,0.49,0.74}
\usepackage[pagebackref,breaklinks,colorlinks,allcolors=cvprblue]{hyperref}

\def\confName{arXiv}
\def\confYear{}

\title{Small Lifters Suffice: Virtual Cameras and Online Learning for Cross-Dataset 3D Human Pose Lifting}
\author{
Guanhua Zhu$^{1}$ \quad
Dan Yan$^{1}$ \quad
Yinong Chen$^{2}$ \quad
Jian Tao$^{2}$ \quad
Xudong Zhang$^{2}$ \quad
Wei Yin$^{1,\dagger}$ \quad
Chenxi Yuan$^{1,\dagger}$\\
$^{1}$New Jersey Institute of Technology \qquad
$^{2}$Texas A\&M University \qquad
{\small $^{\dagger}$Corresponding authors}\\
{\tt\small wei.yin@njit.edu, chenxi.yuan@njit.edu}
}

\newcommand{\pmstd}[1]{\ensuremath{_{\pm#1}}}


\begin{document}
\maketitle
\begin{abstract}
3D human pose lifting is close to saturated on Human3.6M, yet models that score well in-domain lose much of their
accuracy on a new dataset, and many of them have millions of parameters and use future frames, which rules out
on-device, real-time use. We study what actually matters once the camera, subjects and motions change. Across a
4$\times$4 cross-dataset matrix (Human3.6M, MPI-INF-3DHP, 3DPW and an occupational lifting dataset), we find that
(1) model size is not the bottleneck: shrinking GraphMLP 16$\times$ and VideoPose3D 39$\times$ changes cross-dataset error
by only $+2.1$ and $-1.1$\,mm, while making each online update 10--37$\times$ cheaper; and (2) what matters is the training data
and learning from the deployed stream. Training with randomly sampled virtual cameras, 2D noise and bone-length augmentation lowers cross-dataset
error by 28--69\,mm for all six public lifters we retrain. After deployment, label-free online learning from reprojection,
bone-length and calibration-free cross-view consistency, with a shared adaptable skeleton adjacency and parameters carried
across videos, lowers it by a further 11--52\,mm for every lifter we adapt when synchronized views are available, without any 3D label, and brings the mean error of
knee, hip, elbow and shoulder angles down to 4--9$^\circ$. Small lifters adapt in 5--51\,ms
per frame on a single CPU thread, and with one camera, virtual views recover part of the multi-view gain. Building on the
most accurate lifter, GraphMLP, we add a short history and a velocity head for short-horizon forecasting; this 0.63M
causal variant attains the lowest cross-dataset error among the models we retrain (85.5\,mm), and sharing
one block across its passes keeps this accuracy with 0.23M parameters. Code will be made publicly available.
\end{abstract}

\begin{figure}[t]
  \centering
  \includegraphics[width=0.95\linewidth]{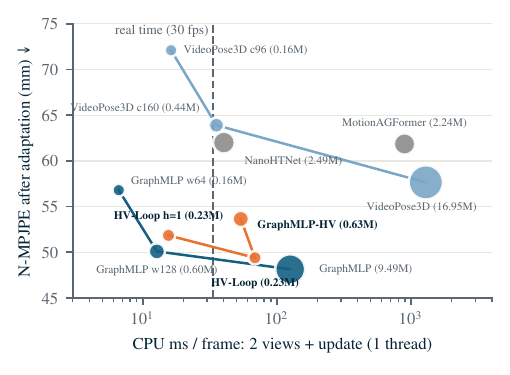}
  \caption{N-MPJPE after online adaptation (mean of the Human3.6M and OccLift targets) vs.\ per-frame CPU cost (two
  views, inference + amortized update, one thread). Bubble area $\propto$ parameters; lines connect the full and scaled-down
  versions of each architecture and, in orange, the three GraphMLP-HV variants. Shrinking costs little accuracy but makes
  on-device learning affordable.}
  \label{fig:teaser}
\end{figure}
\section{Introduction}
\label{sec:intro}
Monocular 3D human pose is increasingly used outside the lab: for ergonomic risk assessment on the shop floor, for
rehabilitation at home and for robots that work next to people. These uses share three requirements. The estimate must
be available now, from past frames only; it must run on a CPU or a small device; and it must work with whatever camera
is at hand, on people and motions that the training set never contained.

Current 2D-to-3D lifters meet none of them well. On Human3.6M~\cite{ionescu2013human3} the error of state-of-the-art
lifters has saturated, and progress is bought with larger models (up to 17M parameters for the models we evaluate) and longer
windows, often centered so that future frames are needed. Yet when the same models are trained on one dataset and tested on
another, their error roughly triples (2.7--3.3$\times$ for the six lifters we retrain with their official recipes, \cref{fig:arrows}). This raises two questions that the
benchmark race leaves open: does the extra capacity help where accuracy is actually lacking, across datasets, and what
does?

We answer both on a 4$\times$4 cross-dataset benchmark: four datasets with different cameras, subjects and activities
(Human3.6M, MPI-INF-3DHP~\cite{mehta2017monocular}, 3DPW~\cite{von2018recovering} and an occupational lifting dataset
recorded with two smartphones and marker-based motion capture); a model is trained on each and tested on all four.
We retrain six public lifters under one protocol. Our findings are:

\noindent\textbf{Training data matter more than architecture.} Virtual-camera training, which re-renders every training
window from a randomly sampled pinhole camera and adds 2D noise and bone-length variation, lowers cross-dataset error by
28--69\,mm for every lifter. After it, GraphMLP~\cite{li2025graphmlp} is the most accurate of the six, both in-domain and
across datasets, so we study it further.

\noindent\textbf{Small lifters are enough.} Narrowing GraphMLP (16$\times$ fewer parameters, 9.49M$\to$0.60M) and
VideoPose3D~\cite{pavllo20193d} (39$\times$ fewer, 16.95M$\to$0.44M) changes their cross-dataset error by only $+2.1$ and
$-1.1$\,mm. The in-domain gains of large models do not carry over to new domains, where the domain gap, not capacity,
dominates the error. Small models infer and update an order of magnitude faster on a CPU, which is what makes learning on
the device possible.

\noindent\textbf{The deployed stream supervises itself.} After deployment, reprojection, bone-length constancy and
calibration-free agreement between synchronized views drive full-parameter online updates that are carried from video to
video. This lowers the error of every lifter we adapt by a further 11--52\,mm. Letting the skeleton adjacency of graph lifters
adapt, as one tensor shared by all layers, is an important part of this gain (3--10\,mm for GraphMLP and GraphMLP-S). With a single camera, virtual views
rendered from the model's own prediction recover part of the multi-view gain.

Finally, real-time applications need the pose slightly ahead of the camera to hide the latency of the pipeline. We extend the
scaled-down GraphMLP with a short history of past frames and a velocity head (GraphMLP-HV, 0.63M parameters), which
predicts the pose one or two frames ahead and attains the lowest cross-dataset error among the models we retrain;
a weight-shared version (GraphMLP-HV-Loop) keeps this accuracy with 0.23M parameters and adapts better online on the
occupational data.

Neither ingredient is new in isolation; viewpoint augmentation and online test-time adaptation, including for
2D-to-3D lifting, have been used before~\cite{gong2021poseaug,cai2024poseirm,zhang2020inference,guan2021bilevel}. Our
contribution is to show, under one protocol and for the lifters we test, that together they make model size a secondary
concern, and that the resulting small models can keep learning on a single CPU thread. Concretely:
\begin{itemize}
  \item A 4$\times$4 cross-dataset study of virtual-camera training with six public lifters (28--69\,mm gain each).
  \item A study of label-free online learning for lifters (carry-over, shared adaptable adjacency, real and virtual views,
        stability, CPU cost) on five public lifters and ours.
  \item The finding that lifters can shrink to about 0.5M parameters at a small cost (at most 2.1\,mm cross-dataset, 7\,mm
        after adaptation), making on-device learning affordable.
  \item GraphMLP-HV, causal GraphMLP variants (0.23--0.63M) with a short history and a velocity head for forecasting.
\end{itemize}

\section{Related Work}
\label{sec:related}
\paragraph{2D-to-3D lifting.} Lifting 2D keypoints to 3D started with a fully connected
baseline~\cite{martinez2017simple} and graph convolutions over the skeleton~\cite{zhao2019semantic}. Video lifters added
temporal convolutions~\cite{pavllo20193d}, spatio-temporal Transformers~\cite{zheng20213d,li2022mhformer,zhang2022mixste,shan2022p,zhu2023motionbert,zhao2023poseformerv2,peng2024ktpformer,liu2025tcpformer},
graph--Transformer hybrids~\cite{yu2023gla,chen2023hdformer,mehraban2024motionagformer},
state-space models~\cite{huang2025posemamba,zhang2025pose,lu2025structure,cui2026sasmamba}, MLP-mixers with graph branches~\cite{li2025graphmlp},
generative multi-hypothesis models~\cite{shan2023diffusion,cai2024disentangled,xu2024finepose,rommel2024manipose,zhang2025champ,wang2026fmpose3d}
and single-frame lifters with enriched inputs~\cite{zheng2025hipart,zheng2026pandapose}. Most use millions to tens of
millions of parameters and windows of up to 243 frames centered on the output frame.
Efficiency-oriented work prunes tokens or frames of long windows~\cite{li2024hourglass,li2025h,bi2026efficient} or designs compact
networks~\cite{cai2025nanohtnet,cui2026sasmamba}, and a few models run causally in real time~\cite{zhang2025pose}. These works measure
efficiency in-domain, mostly on GPUs; we ask how small a lifter can be without losing accuracy on unseen datasets, and time it on one CPU thread.

\paragraph{Cross-dataset generalization.} Data augmentation is the main tool for generalizing lifters. PoseAug learns to
perturb poses, bone lengths and viewpoints~\cite{gong2021poseaug}; later work generates target-like
motions~\cite{gholami2022adaptpose}, aligns global and local statistics~\cite{chai2023global}, combines weak and strong
augmentors~\cite{peng2024dual}, learns camera-invariant features~\cite{cai2024poseirm} or reparameterizes the
input with depth cues~\cite{warner2025auglift}. Multi-view cues can replace 3D labels: UPose3D trains with synthetic data and
cross-view and temporal cues~\cite{davoodnia2024upose3d}, and MVLift lifts motion to 3D from multi-view-consistent 2D
generated by a 2D diffusion model~\cite{li2025lifting}; we use cross-view agreement only as an online training signal.
PoseBench3D~\cite{manzur2025posebench3d} evaluates many lifters across datasets, but most generalization methods are
evaluated in one direction and with one architecture. We use a simple, fixed camera distribution and show on a 4$\times$4 matrix that it
helps every lifter we test.

\paragraph{Test-time adaptation.} Test-time adaptation updates a model on unlabeled target data, \eg by entropy
minimization of normalization layers~\cite{wang2020tent}. For 2D-to-3D lifting, ISO~\cite{zhang2020inference} adapts a
single-frame lifter online with a lift--project--lift cycle loss. For human mesh recovery, online adaptation with 2D
reprojection and temporal priors~\cite{guan2021bilevel,guan2022out}, cyclic adaptation with a motion
denoiser~\cite{nam2023cyclic} and long-term adaptation with motion discretization~\cite{wen2026robust} reduce domain gaps,
at a cost of tens to hundreds of milliseconds per frame on a GPU. Uncertainty-aware test-time
optimization~\cite{wang2026uncertainty} optimizes latent codes per sample. Self-supervised lifting uses the same cues offline: poses are rotated, reprojected and lifted
again~\cite{drover2018can,chen2019unsupervised}, constrained by a camera-elevation prior~\cite{wandt2022elepose}, or made
consistent across uncalibrated~\cite{wandt2021canonpose} or epipolar~\cite{kocabas2019self} views. Our losses follow these
works; we study their use online, on the deployed stream, across architectures and on a CPU. Unlike these, we adapt all parameters of small lifters,
including a shared skeleton adjacency, carry them across videos, and apply the same procedure to every lifter we test.

\section{Method}
\label{sec:method}
\begin{figure*}[t]
  \centering
  \includegraphics[width=0.95\linewidth]{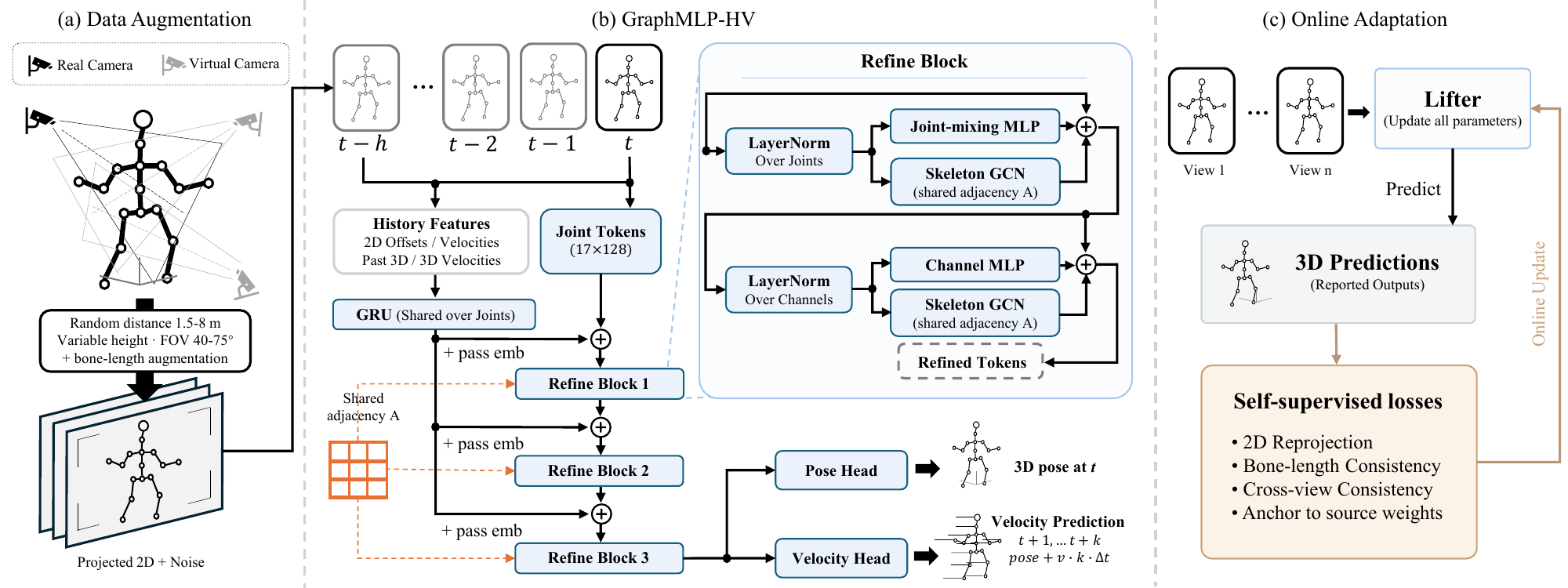}
  \caption{Overview. (a) Data augmentation: every ground-truth 3D window is re-rendered by a random virtual pinhole camera
  (horizontal distance 1.5--8\,m, varying height and azimuth, horizontal FOV 40--75$^\circ$) with bone-length augmentation,
  and 2D noise is added to the projection. (b) GraphMLP-HV, our causal variant of GraphMLP (the recipe in (a) and (c) applies to any
  lifter): joint tokens of the current frame are refined by three blocks, each a joint-mixing MLP and a channel MLP with
  parallel skeleton graph convolutions; per-joint history features of the past frames are encoded by a GRU shared over
  joints and added before every block with a pass embedding. A pose head outputs the 3D pose at $t$; a velocity head
  extrapolates it to $t{+}k$. (c) Online adaptation: every frame of all synchronized views is first predicted (these are the
  reported outputs); then all parameters, including the skeleton adjacency shared by all graph convolutions, are updated
  from label-free losses, anchored to the source weights and carried across videos.}
  \label{fig:framework}
\end{figure*}

\subsection{Problem setting}
\label{sec:setting}
A lifter $f_\theta$ maps 2D keypoints $\mathbf{x}_{t-h:t}\in\mathbb{R}^{(h+1)\times17\times2}$ of the current and $h$ past
frames to the root-relative 3D pose $\mathbf{P}_t\in\mathbb{R}^{17\times3}$; no future frame is used. It is trained on one
dataset and then runs, without any 3D label, on a stream from another (new cameras, subjects and motions). When several synchronized cameras observe the scene (two smartphones in our occupational data,
four in Human3.6M), each view is lifted independently; the other views are used only as a training signal for adaptation and to verify
limb flips (\cref{sec:tta}), and no calibration between them is assumed. Our two ingredients, virtual-camera training (\cref{sec:vcam}) and online adaptation
(\cref{sec:tta}), are model-agnostic: they only need 2D--3D training pairs with camera intrinsics and a differentiable
lifter, and we apply them unchanged to the lifters in \cref{sec:exp}.

\subsection{Training with virtual cameras}
\label{sec:vcam}
Cross-dataset error of 2D-to-3D lifters is largely driven by the camera: a lifter trained on Human3.6M has only seen four
cameras at chest height and 3--6\,m distance, and fails when the test camera is low, close, wide-angle or tilted. We
therefore re-render every training window with a randomly sampled camera, so that the source set covers the viewpoints of
any plausible deployment.

\paragraph{Virtual camera.} For a training window with ground-truth 3D joints $\mathbf{Y}$ in the original camera frame,
we place a pinhole camera at a horizontal distance from the mean pelvis drawn log-uniformly in $[1.5,8]$\,m, at height
$\mathcal{U}(-0.5,1.0)$\,m above it and at a uniformly random azimuth, looking at the pelvis (jittered by
$\pm0.2$\,m) with roll $\mathcal{U}(-5^\circ,5^\circ)$ and horizontal field of view $\mathcal{U}(40^\circ,75^\circ)$; the world
up direction is the original camera's $-y$ axis. One camera is drawn per window and shared by all its frames, so the
motion stays physically consistent. The window is rigidly transformed into the virtual camera and projected; windows with
a joint closer than 0.3\,m or outside the central 95\% of the image are rejected. The 3D target is expressed in the virtual camera,
so the model learns the view-dependent mapping rather than a canonical pose.

\paragraph{2D noise.} Ground-truth projections are cleaner than any detector. We add a per-window, per-joint Gaussian offset
(standard deviation 0.01) and a per-frame jitter (standard deviation 0.01/3), in units of half the image width, to the virtual 2D.
The per-window term mimics systematic keypoint-definition differences between datasets; the per-frame term mimics
detector jitter.

\paragraph{Bone-length augmentation.} To cover subjects of other body proportions, the skeleton is rebuilt by forward
kinematics with a global scale $\mathcal{U}(0.88,1.12)$ times a per-bone-class scale $\mathcal{U}(0.9,1.1)$ (left and right
bones share a class), keeping every bone direction and the pelvis position; the 2D is moved by the change of the
projection so that 2D and 3D stay consistent (probability 0.8, applied before the virtual camera).

For GraphMLP-HV every window is used both in its original and in a virtual view; for the baselines, whose batch size and
schedule we keep, half of the samples of each batch are replaced by their virtual view. Nothing else in their training
recipes changes.

\subsection{Online self-supervised adaptation}
\label{sec:tta}
After deployment the model sees an unlabeled stream. We update it on the fly, prequentially: every frame is predicted
first, and these predictions are the ones we score; only afterwards does the model learn from the frames it has already
seen.

\paragraph{Losses.} Every $C{=}8$ frames we take a buffer of the last 32 frames (subsampled every 4th frame, \ie 8 frames) from all
synchronized views and minimize
\begin{equation}
  \mathcal{L} = \sum_v \Big(\mathcal{L}^{v}_{\text{proj}} + 0.1\,\mathcal{L}^{v}_{\text{bone}}\Big)
              + 3\,\mathcal{L}_{\text{view}} + \lambda\,\lVert\theta-\theta_0\rVert^2 .
\end{equation}
$\mathcal{L}_{\text{proj}}$ is the perspective reprojection error of the predicted pose under the known intrinsics, with the
root translation solved in closed form and the error normalized by the 2D pose size, so it is scale-free.
$\mathcal{L}_{\text{bone}}$ is the coefficient of variation of each bone length over the buffer (a person does not change
size). $\mathcal{L}_{\text{view}}$ is a calibration-free cross-view consistency: the predictions of the views are
scale-normalized and rotated onto their mean by Kabsch alignment, and their remaining difference is penalized; it resolves
the depth ambiguity that reprojection alone cannot. The anchor keeps the weights close to the source model $\theta_0$
($\lambda{=}1$). One Adam step (learning rate $3\times10^{-4}$) is taken per update.

\paragraph{What is updated.} All parameters are updated, and they are carried over from one video to the next instead of
being reset, so the model keeps improving with use. For graph-based lifters this includes the skeleton adjacency of the
graph convolutions. Official GraphMLP stores its adjacency as a single tensor shared by all layers and frozen during
training; we let this one shared adjacency adapt at test time, and apply the same rule to every graph lifter (for
MotionAGFormer we make its fixed spatial adjacency one shared, adaptable tensor; NanoHTNet's modulated adjacency is
already a parameter). A shared adjacency adds 1{,}156 adaptable values and, as we show in \cref{sec:exp}, accounts for a
large part of the adaptation gain; separate copies per layer adapt much less well. For GraphMLP-HV, gradients also flow
through the 3D predictions it feeds back as history.

\paragraph{Training-free flip verification.} Monocular lifting often flips a limb front-to-back. For each limb we form the
four candidates that keep bone lengths and 2D projections but flip the elbow/wrist (knee/ankle) along the camera ray, and
pick the candidate that agrees best with the other views after a torso-based rotation alignment; a knee rule rejects
candidates that bend the knee against its anatomical direction (sign convention taken from the training data). It needs no training and is applied identically to all models, with and without adaptation.

\subsection{GraphMLP-HV: history and velocity}
\label{sec:model}
GraphMLP~\cite{li2025graphmlp} is the most accurate of the six lifters after our augmentation (\cref{sec:exp_aug}) and
loses little when scaled down (\cref{sec:exp_scale}), so we build on its width-128 version. GraphMLP is a single-frame
model: it cannot tell how fast a joint moves, which a real-time pipeline needs to predict the pose a frame or two ahead
and hide its own latency. GraphMLP-HV (\cref{fig:framework}b) keeps the GraphMLP backbone unchanged and adds two parts.

\paragraph{Backbone (as GraphMLP).} Each 2D joint of the current frame is embedded to 128 channels and passed through
three blocks: a LayerNorm over joints followed by a joint-mixing MLP ($17\!\to\!64\!\to\!17$) in parallel with a skeleton
graph convolution, then a LayerNorm over channels followed by a channel MLP ($128\!\to\!256\!\to\!128$) in parallel with a
graph convolution, both residual. The graph convolutions use the official four-partition skeleton adjacency, one tensor
shared by all blocks.

\paragraph{Added: history.} The $h{=}8$ past frames are summarized per joint by a GRU shared over joints, whose inputs
are the 2D offsets to the current frame, the 2D velocities, and the model's own past 3D predictions and velocities; the result is added to the
features before every block together with a learned pass embedding. Only past frames are used, so the model is strictly
causal.

\paragraph{Added: velocity head.} Besides the pose head that gives $\mathbf{P}_t$, a velocity head gives
$\mathbf{V}_t$, and the forecast $\mathbf{P}_t + k\,\Delta t\,\mathbf{V}_t$ ($k{=}1,2$) is supervised with the future
ground truth. The model has 0.63M parameters (GraphMLP width 128: 0.60M) and is trained with the 3D position loss of every
block and the forecast loss, with AdamW (weight decay 0.01, warm-up, 182k steps) and left--right flip augmentation; at
test time the prediction is averaged with its flip.

\paragraph{A family of three models.} Because the blocks of GraphMLP have the same shape, they can also share weights:
GraphMLP-HV-Loop applies \emph{one} block four times, distinguished only by the pass embedding and supervised after every
pass. This cuts the parameters to 0.23M but slightly increases the computation (175M vs.\ 132M MACs), since the block runs
four times instead of three distinct blocks once. GraphMLP-HV-Loop
($h{=}1$) keeps only the previous frame and only 2D history features, which removes most of the cost of re-lifting the
history (16M instead of 175M MACs per frame). All three keep the velocity head. \Cref{tab:scale,tab:tta} report
all three side by side.

\section{Benchmark and Setup}
\label{sec:setup}
\paragraph{Datasets.} Human3.6M~\cite{ionescu2013human3} (studio, 4 cameras, 50\,fps; S1, S5--S8 for training, S9, S11 for
testing), MPI-INF-3DHP~\cite{mehta2017monocular} (S1--S8 with 8 cameras for training, test set TS1--TS6 with its official valid frames), 3DPW~\cite{von2018recovering}
(in-the-wild, moving phone camera, official split) and an occupational lifting dataset: 10 subjects performing manual
lifting, filmed by two smartphones at 60\,fps with synchronized marker-based motion capture (69 minutes per view; 8 subjects for
training, 2 for testing). A model is trained on each dataset and tested on all four, giving a 4$\times$4 matrix
of 4 in-domain (ID) and 12 cross-dataset (XD) cells. Inputs are ground-truth 2D projections, so differences reflect lifting,
not detection.

\paragraph{Metric.} Joint definitions differ between datasets for the head, neck and spine, so we score the 12 limb joints
(hips, knees, ankles, shoulders, elbows, wrists) after centering on the mid-hip and a per-frame optimal scale
(N-MPJPE, mm). ID and XD are the means over the respective cells. Online results are given for two targets with
synchronized multi-view video, Human3.6M (10 four-view test takes) and the occupational dataset (OccLift, all two-view test takes, 13 minutes per view),
averaged over the three other sources.

\paragraph{Baselines.} SimpleBaseline~\cite{martinez2017simple}, VideoPose3D~\cite{pavllo20193d},
NanoHTNet~\cite{cai2025nanohtnet}, MotionAGFormer~\cite{mehraban2024motionagformer}, PoseMamba~\cite{huang2025posemamba} and
GraphMLP~\cite{li2025graphmlp}, all from their public code with their own recipes; video models predict the last frame of
their window, so that they are causal. Every model is trained in three configurations (official, + bone-length augmentation, + full
augmentation); the scaled-down variants change only the width. CPU cost is measured by running the online-adaptation loop on
the longest OccLift test take (two views, 647 frames each); PoseMamba needs CUDA-only kernels and is not timed. Adaptation hyperparameters (learning rate, anchor, loss weights, buffer, flip check, virtual views) were chosen
once, on an earlier GraphMLP-HV variant with the Human3.6M and OccLift streams, and fixed for all models; 3DPW and 3DHP
(\cref{tab:views}) were never used.

\section{Experiments}
\label{sec:exp}

\subsection{Augmentation helps every lifter}
\label{sec:exp_aug}
\begin{figure}[t]
  \centering
  \includegraphics[width=0.95\linewidth]{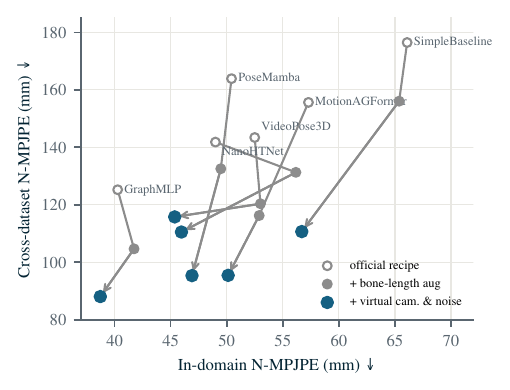}
  \caption{In-domain vs.\ cross-dataset N-MPJPE of six public lifters trained with their official recipe (open), with
  bone-length augmentation (gray) and with our full augmentation (black: + virtual cameras and 2D noise). Cross-dataset
  error drops by 28--69\,mm for every model.}
  \label{fig:arrows}
\end{figure}
\Cref{fig:arrows} retrains six public lifters in three configurations each. Bone-length augmentation alone lowers the cross-dataset
error (XD, mean of the 12 off-diagonal cells) by 10--39\,mm; adding virtual cameras and 2D noise brings the total to
28--69\,mm (\eg GraphMLP 125.2$\to$88.0, PoseMamba 163.9$\to$95.3). In-domain error improves as well for all six models.
Removing virtual cameras, 2D noise or bone-length augmentation raises XD by 16--26\,mm on an earlier GraphMLP-HV variant (from 86.6 to
112.5, 102.3 and 103.4\,mm, respectively; \cref{tab:s_augabl}). Viewpoint
coverage, not architecture, is the first-order factor of cross-dataset error: augmentation changes the error of every
model by about as much as, or more than, the remaining spread between models (88--116\,mm).

\subsection{Small lifters are enough}
\label{sec:exp_scale}
\begin{table*}[t]
\centering\small
\caption{Scaling down mainstream lifters (all with our augmentation). ID/XD: mean N-MPJPE (mm, 12 limb joints) of the 4
in-domain and 12 cross-dataset cells; Online: after adaptation with carry-over (mean over 3 sources). MACs per frame (one view).
CPU: one EPYC 7763 thread, per frame and view; update: one step per 8 frames on 2 views, amortized. Accuracy:
mean$_{\pm\mathrm{s.d.}}$ over 5 training seeds for all models, each adapted once. Bold/underline: best/second mean.}
\label{tab:scale}
\setlength{\tabcolsep}{7.5pt}\renewcommand{\arraystretch}{0.92}
\begin{tabular}{lrrrrcccc}
\toprule
 & & & \multicolumn{2}{c}{CPU (ms/frame)} & \multicolumn{2}{c}{Source model} & \multicolumn{2}{c}{Online} \\
\cmidrule(lr){4-5}\cmidrule(lr){6-7}\cmidrule(lr){8-9}
Model & Params & MACs & infer & update & ID & XD & H36M & OccLift \\
\midrule
GraphMLP~\cite{li2025graphmlp} & 9.49M & 177M & 15.5 & 94.2 & 38.7\pmstd{0.4}& 88.0\pmstd{0.5}& 57.9\pmstd{1.2}& \textbf{38.4}\pmstd{0.9}\\
\quad width 128 (GraphMLP-S) & 0.60M & 11.8M & \underline{1.5} & \underline{9.7} & 40.2\pmstd{0.5}& 90.1\pmstd{0.5}& 58.3\pmstd{1.4}& \underline{41.9}\pmstd{1.1}\\
\quad width 64 & 0.16M & 3.2M & \textbf{0.8} & \textbf{5.0} & 42.2\pmstd{0.3}& 93.2\pmstd{0.4}& \underline{56.5}\pmstd{0.9}& 57.1\pmstd{1.4}\\
\midrule
VideoPose3D~\cite{pavllo20193d} & 16.95M & 2609M & 139.3 & 1005.5 & 45.4\pmstd{0.5}& 115.8\pmstd{0.3}& 65.7\pmstd{1.8}& 49.6\pmstd{1.6}\\
\quad 160 ch.\ (VideoPose3D-S) & 0.44M & 67.0M & 4.2 & 26.9 & 60.6\pmstd{0.4}& 114.7\pmstd{0.5}& 71.3\pmstd{1.7}& 56.5\pmstd{1.8}\\
\quad 96 channels & 0.16M & 25.1M & 1.9 & 12.4 & 72.2\pmstd{0.5}& 125.8\pmstd{0.4}& 79.3\pmstd{0.9}& 64.9\pmstd{1.1}\\
\midrule
GraphMLP-HV (ours) & 0.63M & 132M & 6.8 & 40.0 & \textbf{38.1}\pmstd{0.5} & \textbf{85.5}\pmstd{0.3} & 57.7\pmstd{3.8} & 49.6\pmstd{1.7} \\
GraphMLP-HV-Loop (ours) & 0.23M & 175M & 8.8 & 50.8 & \underline{38.4}\pmstd{0.4} & \underline{85.7}\pmstd{0.7} & \textbf{56.2}\pmstd{2.1} & 42.6\pmstd{0.9} \\
GraphMLP-HV-Loop, $h{=}1$ (ours) & 0.23M & 16.3M & 2.0 & 11.5 & 40.1\pmstd{0.2} & 88.3\pmstd{0.2} & 61.1\pmstd{0.3} & 42.6\pmstd{1.5} \\
\bottomrule
\end{tabular}
\end{table*}
\Cref{tab:scale} shrinks two mainstream lifters by reducing their width only, keeping depth, receptive field and the
training recipe. Cutting GraphMLP 16$\times$ (9.49M$\to$0.60M) costs 1.5\,mm in-domain and 2.1\,mm cross-dataset;
cutting VideoPose3D 39$\times$ (16.95M$\to$0.44M) does not increase cross-dataset error at all (115.8$\to$114.7), although
its in-domain error rises by 15\,mm: the in-domain advantage of large models does not transfer, as the domain gap, not
capacity, dominates the error. After online adaptation the small
models stay within 0.4--7\,mm of the large ones (GraphMLP-S: 58.3 vs.\ 57.9 on Human3.6M, within one s.d.; 41.9 vs.\ 38.4 on OccLift) while each
update is 10--37$\times$ cheaper (9.7 vs.\ 94\,ms and 27 vs.\ 1006\,ms per frame). There is a floor: at 0.16M parameters
both families lose 5--10\,mm cross-dataset relative to the full models and adapt markedly worse on OccLift, so around half a million parameters is a
safe size. The GraphMLP-HV family follows the same pattern. GraphMLP-HV reaches the lowest cross-dataset error
(85.5\,mm) at 0.63M; replacing its three blocks by one block applied four times (GraphMLP-HV-Loop) keeps this accuracy (85.7\,mm) with a
third of the parameters (0.23M) and adapts better on OccLift (42.6 vs.\ 49.6\,mm, on par with GraphMLP-S; on Human3.6M the two
are within one s.d.), where GraphMLP-HV lags almost entirely because of the Human3.6M$\to$OccLift source (\cref{tab:s_persource}). Of its 4.6\,mm lead over GraphMLP-S, the GraphMLP-HV training recipe accounts for 1.3\,mm (GraphMLP-S trained with
it: 88.8 instead of 90.1\,mm), the history and velocity head for the remaining 3.3\,mm. Weight sharing saves parameters but not computation; keeping a single history frame
(GraphMLP-HV-Loop, $h{=}1$) cuts the computation tenfold at a cost of 2.6\,mm cross-dataset. The HV models infer more
slowly than GraphMLP-S because they re-lift the history, but they predict velocity: the 2-frame forecast of GraphMLP-HV is
better than holding the last pose and than constant-velocity extrapolation (75.54 vs.\ 76.96 and 76.45\,mm over the 4$\times$4 matrix). Including updates on two views, only
GraphMLP at widths 128 and 64, VideoPose3D with 96 channels and GraphMLP-HV-Loop ($h{=}1$) stay below 33\,ms per frame (\cref{fig:teaser}); the other HV
models infer in under 9\,ms per view but must update less often to reach 30\,fps.

\subsection{Online learning helps every lifter}
\label{sec:exp_tta}
\begin{table*}[t]
\centering\small
\caption{Online adaptation (mean over 3 sources). N-MPJPE (mm) with flip verification; joint-angle error ($^\circ$; knee, hip,
elbow, shoulder) of raw predictions. None: no update; reset: adapted per video; carry: carried across videos. Bold/underline:
best/second in the top block; seeds as in \cref{tab:scale}. Bottom: adjacency frozen (ours: also no history gradients).}
\label{tab:tta}
\setlength{\tabcolsep}{4.5pt}\renewcommand{\arraystretch}{0.92}
\begin{tabular}{lccccccccccc}
\toprule
 & \multicolumn{5}{c}{Human3.6M} & & \multicolumn{5}{c}{OccLift} \\
\cmidrule(lr){2-6}\cmidrule(lr){8-12}
 & \multicolumn{3}{c}{N-MPJPE (mm)} & \multicolumn{2}{c}{Angle ($^\circ$)} & & \multicolumn{3}{c}{N-MPJPE (mm)} & \multicolumn{2}{c}{Angle ($^\circ$)} \\
\cmidrule(lr){2-4}\cmidrule(lr){5-6}\cmidrule(lr){8-10}\cmidrule(lr){11-12}
Model & none & reset & carry & none & carry & & none & reset & carry & none & carry \\
\midrule
GraphMLP & 93.2\pmstd{0.5}& \textbf{60.8}\pmstd{1.1}& 57.9\pmstd{1.2}& 10.7\pmstd{0.2}& \underline{6.6}\pmstd{0.5}&  & 63.9\pmstd{0.9}& 52.0\pmstd{1.1}& \textbf{38.4}\pmstd{0.9}& \underline{7.8}\pmstd{0.2}& \textbf{4.0}\pmstd{0.2}\\
GraphMLP-S & 93.7\pmstd{0.5}& 62.0\pmstd{1.1}& 58.3\pmstd{1.4}& 10.7\pmstd{0.2}& 6.8\pmstd{0.5}&  & 67.1\pmstd{1.0}& 54.5\pmstd{1.2}& 41.9\pmstd{1.1}& 8.5\pmstd{0.3}& \underline{4.3}\pmstd{0.2}\\
VideoPose3D & 118.1\pmstd{0.8}& 64.3\pmstd{1.3}& 65.7\pmstd{1.8}& 14.0\pmstd{0.3}& 7.2\pmstd{0.5}&  & 74.2\pmstd{1.2}& \underline{48.8}\pmstd{1.4}& 49.6\pmstd{1.6}& 9.6\pmstd{0.3}& 6.1\pmstd{0.4}\\
VideoPose3D-S & 114.6\pmstd{0.7}& 75.6\pmstd{1.4}& 71.3\pmstd{1.7}& 14.9\pmstd{0.5}& 8.7\pmstd{0.6}&  & 84.5\pmstd{1.3}& 56.7\pmstd{1.5}& 56.5\pmstd{1.8}& 12.7\pmstd{0.4}& 7.9\pmstd{0.5}\\
NanoHTNet & 110.8\pmstd{0.7}& 76.6\pmstd{1.5}& 72.3\pmstd{1.8}& 12.8\pmstd{0.3}& 8.3\pmstd{0.6}&  & 97.8\pmstd{1.5}& 55.7\pmstd{1.4}& 51.7\pmstd{1.7}& 9.5\pmstd{0.3}& 5.6\pmstd{0.4}\\
MotionAGFormer & 99.1\pmstd{0.6}& 81.8\pmstd{1.5}& 76.9\pmstd{1.9}& \underline{10.4}\pmstd{0.4}& 8.2\pmstd{0.5}&  & 69.7\pmstd{1.1}& 55.1\pmstd{1.4}& 47.0\pmstd{1.6}& 8.0\pmstd{0.3}& 6.6\pmstd{0.4}\\
PoseMamba & 94.9\pmstd{0.5}& 64.9\pmstd{1.1}& 58.7\pmstd{1.0}& \textbf{10.2}\pmstd{0.3}& \textbf{6.5}\pmstd{0.5}&  & 61.3\pmstd{0.9}& \textbf{44.5}\pmstd{1.1}& \underline{41.5}\pmstd{1.2}& \textbf{7.3}\pmstd{0.2}& 5.0\pmstd{0.3}\\
GraphMLP-HV & \underline{89.9}\pmstd{0.1} & 63.0\pmstd{2.7} & \underline{57.7}\pmstd{3.8} & 10.6\pmstd{0.1} & 7.0\pmstd{0.3} &  & \textbf{60.5}\pmstd{1.0} & 49.8\pmstd{1.3} & 49.6\pmstd{1.7} & 8.4\pmstd{0.0} & 5.7\pmstd{0.2} \\
GraphMLP-HV-Loop & \textbf{89.7}\pmstd{0.3} & \underline{61.8}\pmstd{0.5} & \textbf{56.2}\pmstd{2.1} & 10.6\pmstd{0.2} & 6.7\pmstd{0.3} &  & \underline{61.0}\pmstd{1.1} & 49.2\pmstd{1.6} & 42.6\pmstd{0.9} & 8.5\pmstd{0.5} & 5.2\pmstd{0.4} \\
HV-Loop, $h{=}1$ & 95.0\pmstd{0.4} & 66.0\pmstd{0.4} & 61.1\pmstd{0.3} & 11.1\pmstd{0.3} & 7.3\pmstd{0.1} &  & 64.1\pmstd{1.1} & 49.4\pmstd{1.0} & 42.6\pmstd{1.5} & 8.8\pmstd{0.1} & 5.5\pmstd{0.0} \\
\midrule
\multicolumn{12}{l}{\emph{adjacency frozen}} \\
GraphMLP          & 93.2\pmstd{0.5}& 63.6\pmstd{1.0}& 61.2\pmstd{1.4}& 10.7\pmstd{0.2}& 7.0\pmstd{0.3}& & 63.9\pmstd{0.9}& 52.2\pmstd{1.1}& 44.3\pmstd{1.4}& 7.8\pmstd{0.3}& 4.4\pmstd{0.3}\\
GraphMLP-S        & 93.7\pmstd{0.5}& 67.6\pmstd{1.2}& 62.3\pmstd{1.5}& 10.7\pmstd{0.2}& 7.2\pmstd{0.3}& & 67.1\pmstd{1.0}& 56.2\pmstd{1.3}& 52.1\pmstd{1.5}& 8.5\pmstd{0.4}& 5.0\pmstd{0.3}\\
GraphMLP-HV & 89.9\pmstd{0.1} & 75.2\pmstd{1.2} & 73.4\pmstd{1.2} & 10.6\pmstd{0.1} & 8.6\pmstd{0.0} &  & 60.5\pmstd{1.0} & 53.3\pmstd{0.1} & 56.8\pmstd{0.4} & 8.4\pmstd{0.0} & 7.0\pmstd{0.2} \\
\bottomrule
\end{tabular}
\end{table*}
\begin{figure}[!t]
  \centering
  \includegraphics[width=0.95\linewidth]{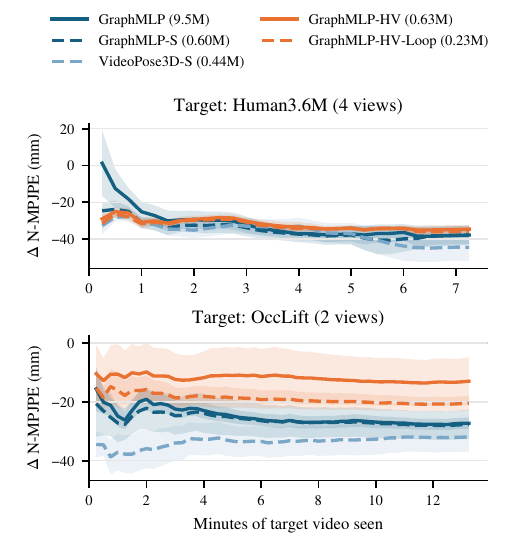}
  \caption{Better with use. $\Delta$\,N-MPJPE: mean change from online adaptation with carry-over (relative to no update),
  accumulated from the start of the stream up to each time point, vs.\ minutes of target video seen. Lines: mean over
  the 3 source datasets and 5 training seeds; bands: $\pm$1 standard error. Raw predictions without flip verification.}
  \label{fig:tta}
\end{figure}
\begin{figure*}[t]
  \centering
  \includegraphics[width=0.95\linewidth]{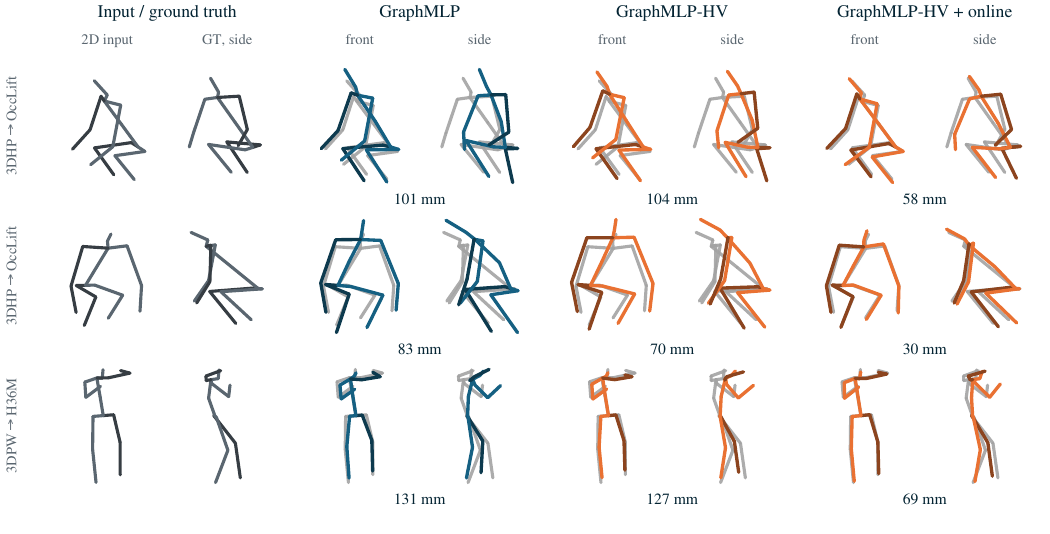}
  \caption{Qualitative cross-dataset results (training $\rightarrow$ test; GraphMLP: 9.49M). Gray: ground truth; color:
  prediction, right limbs darker. First pair: 2D input and side view of the ground truth. Each 3D result is shown from the
  real camera (front; the ground truth matches the 2D input) and from its right (side; front--back errors show). Per-frame N-MPJPE; typical cases.}
  \label{fig:qual}
\end{figure*}

Online adaptation lowers the error of every lifter we adapt (all except SimpleBaseline) on both targets (\cref{tab:tta}), by 22--52\,mm on Human3.6M and
11--46\,mm on OccLift, without any 3D label. Joint angles improve accordingly: the mean error of knee, hip, elbow and shoulder angles drops from 10--15$^\circ$ to
6.5--8.7$^\circ$ on Human3.6M and from 7--13$^\circ$ to 4.0--7.9$^\circ$ on OccLift. Carrying the parameters across videos is better than resetting them for nine of
the ten models on both targets (VideoPose3D is the exception, within one s.d.), most clearly on OccLift, whose takes last only 7--11\,s, too short for a per-video model to adapt. \Cref{fig:tta} shows that most of the gain appears within the first minute (only the 9.5M GraphMLP shows no gain in the first seconds on Human3.6M) and that for most models the average gain keeps
growing with use: on Human3.6M from about $-30$\,mm after one minute to $-35$ to $-45$\,mm after seven, and for both
GraphMLP models on OccLift from about $-20$ to $-28$\,mm over 13 minutes (there, VideoPose3D-S settles near $-32$,
GraphMLP-HV-Loop near $-20$ and GraphMLP-HV near $-12$\,mm). With the anchor, no model drifts or collapses. Adapting the shared skeleton adjacency matters:
freezing it costs GraphMLP 3--6\,mm and GraphMLP-S 4--10\,mm after carry-over (GraphMLP-HV: 7--16\,mm, also without
history gradients). The adjacency should be one shared tensor: a GraphMLP-S trained with the GraphMLP-HV recipe (not the model of \cref{tab:tta})
reaches 47.1\,mm on OccLift with a shared adjacency, 53.4 with per-layer copies and 56.7 with a frozen one (\cref{tab:s_adjacency}). \begin{table}[t]
\centering\small
\caption{Cost of online adaptation per frame. Top: published online adaptation methods for image-based human mesh
recovery, single view, total time for 160 frames on an RTX 3080Ti GPU as reported in~\cite{wen2026robust}, divided by 160
(--: not reported); these include the image backbone and are not directly comparable. Bottom: lifters with our
adaptation, measured on one CPU thread (AMD EPYC 7763), two views; one update every 8 frames, amortized per frame.}
\label{tab:cost}
\setlength{\tabcolsep}{4pt}\renewcommand{\arraystretch}{0.92}
\resizebox{\linewidth}{!}{%
\begin{tabular}{lcrrr}
\toprule
Method & Device & Params & ms / update & ms / frame \\
\midrule
BOA~\cite{guan2021bilevel}        & GPU & -- & -- & 160 \\
DynaBOA~\cite{guan2022out}        & GPU & -- & -- & 386 \\
CycleAdapt~\cite{nam2023cyclic}   & GPU & -- & -- & 38 \\
OTTPA~\cite{wen2026robust}        & GPU & -- & -- & 43 \\
\midrule
GraphMLP                          & CPU & 9.49M  & 754  & 94.2 \\
GraphMLP-S (w128)            & CPU & 0.60M  & 77   & 9.7 \\
GraphMLP (w64)               & CPU & 0.16M  & 40   & 5.0 \\
VideoPose3D                       & CPU & 16.95M  & 8044 & 1005.5 \\
VideoPose3D-S (c160)           & CPU & 0.44M  & 215  & 26.9 \\
NanoHTNet                         & CPU & 2.49M  & 248  & 30.9 \\
MotionAGFormer                    & CPU & 2.24M  & 5245 & 655.6 \\
GraphMLP-HV                       & CPU & 0.63M  & 320  & 40.0 \\
\quad w/o history gradient        & CPU & 0.63M  & 166  & 20.8 \\
GraphMLP-HV-Loop                  & CPU & 0.23M  & 406  & 50.8 \\
HV-Loop, $h{=}1$          & CPU & 0.23M  & 92   & 11.5 \\
\bottomrule
\end{tabular}}
\end{table}
The cost of adaptation scales with model size (\cref{tab:scale,tab:cost}, one CPU thread): small lifters update in 5--51\,ms per
frame, NanoHTNet in 31\,ms, while VideoPose3D and MotionAGFormer need 1.0 and 0.66\,s, which rules out on-device learning
for them; published online adaptation methods for mesh recovery need 38--386\,ms per frame on a GPU (\cref{tab:cost}). For GraphMLP-HV, half of the update cost comes
from back-propagating through the history (40.0 vs.\ 20.8\,ms). \Cref{fig:qual} shows typical frames; in these examples
online learning mainly corrects the front--back placement of limbs and the trunk inclination of lifting postures.

\begin{table}[t]
\centering\small
\caption{Online learning with real and virtual views (N-MPJPE, mm; raw, no flip verification; mean over 3 sources
and 5 training seeds). Virtual views: the model's own prediction re-rendered at azimuths 90$^\circ$, 180$^\circ$ and
270$^\circ$. --: not applicable (single-camera test videos). $^\dagger$Scored on both views (no update: 63.9/92.4 for
GraphMLP-HV, 70.5/96.5 for GraphMLP-S).}
\label{tab:views}
\setlength{\tabcolsep}{4pt}\renewcommand{\arraystretch}{0.92}
\begin{tabular}{lcccc}
\toprule
Views for adaptation & OccLift & H36M & 3DPW & 3DHP \\
\midrule
\multicolumn{5}{l}{\emph{GraphMLP-HV}} \\
\quad none (no update)            & 62.8 & 95.4 & 83.3 & 100.3 \\
\quad 1 real                      & 59.2 & 88.6 & 79.0 & 97.9 \\
\quad 1 real + 3 virtual          & \textbf{49.0} & 82.7 & \textbf{70.1} & \textbf{95.9} \\
\quad 2 real$^\dagger$            & 50.9 & \textbf{59.3} & -- & -- \\
\midrule
\multicolumn{5}{l}{\emph{GraphMLP-S}} \\
\quad none (no update)            & 69.7 & 97.0 & 84.2 & 107.1 \\
\quad 1 real                      & 59.4 & 89.7 & 72.6 & 109.7 \\
\quad 1 real + 3 virtual          & 48.5 & 83.2 & \textbf{67.6} & \textbf{102.5} \\
\quad 2 real$^\dagger$            & \textbf{42.7} & \textbf{58.6} & -- & -- \\
\bottomrule
\end{tabular}
\end{table}
\paragraph{One camera.} 3DPW and 3DHP have single-camera test videos, so cross-view consistency is unavailable, and
reprojection alone helps little or even hurts because it cannot resolve depth (\cref{tab:views}). Asking the lifter to agree with itself on three
virtual views of its own prediction (azimuth 90, 180 and 270$^\circ$) is consistently better: it recovers more than a third of
the gain of two real views on Human3.6M (38\% for GraphMLP-HV, 36\% for GraphMLP-S, each relative to its own no-update
error), gives about the same gain as two real views on OccLift for
GraphMLP-HV ($-13.8$ vs.\ $-13.0$\,mm, each relative to its own no-update error), and lowers the 3DPW error of all five lifters we tested by 6--19\,mm (\cref{tab:s_pv_single}). A single virtual view
at the real camera position is not reliable (\cref{tab:s_pv_single,tab:s_pv_multi}), and 3DHP, whose test videos have few labeled frames, gains at
most 6\,mm (\cref{tab:s_pv_single}).

\section{Limitations and Conclusion}
\label{sec:conclusion}
\paragraph{Limitations.} Inputs are ground-truth 2D projections; with a detector every model degrades (\cref{sec:s_det}).
Adaptation works best with two or more synchronized cameras; with one, virtual views recover only part of the gain.
Adapting from Human3.6M to the occupational data remains hard for some models, including ours.

\paragraph{Conclusion.} Across four datasets and six lifters, accuracy on new data is limited by the training data and by
the absence of adaptation, not by model size. Lifters of about 0.5M parameters, trained with virtual cameras and 2D noise
and updated online from the unlabeled stream, come within 7\,mm of models 16--39$\times$ larger and keep learning on one
CPU thread.

{
    \small
    \bibliographystyle{ieeenat_fullname}
    \bibliography{main}
}

\clearpage
\appendix

\noindent This appendix gives the implementation details (\cref{sec:s_impl}) and the additional results referred to
in the main text: the augmentation study including a comparison with PoseAug and an ablation on the final model
(\cref{sec:s_aug}), the full cross-dataset matrices and further scaled-down lifters (\cref{sec:s_scale}), a breakdown of
online adaptation by source, adjacency, and flip verification (\cref{sec:s_tta}), single-camera adaptation with
virtual views (\cref{sec:s_pv}), velocity heads on other lifters (\cref{sec:s_vel}) and detected 2D inputs
(\cref{sec:s_det}). All numbers are N-MPJPE in mm on the 12 limb joints unless stated otherwise.

\section{Implementation details}
\label{sec:s_impl}

\paragraph{Occupational lifting dataset (OccLift).} Ten subjects perform 528 box-lifting trials (69 minutes) with
four lifting patterns between floor and overhead height. Two synchronized
smartphones record at 60\,fps, about 65$^\circ$ apart and 3.7\,m from the subject, and are calibrated against a
marker-based motion-capture system (120\,Hz) that gives the 3D joints in the Human3.6M 17-joint layout. Projecting the
motion-capture joints into the videos agrees with an image-based 2D detector to a median of 9--13 pixels, so
synchronization and calibration are consistent. Eight subjects are used for training and two for testing (122 two-view
test takes, 13.4 minutes per view). Markers are occasionally occluded; the motion-capture software fills these gaps, and
all limb joints are directly measured in 24.5\% of the test frames. All test frames are scored.

\paragraph{Other datasets.} Human3.6M: S1, S5--S8 for training and S9, S11 for testing, all four cameras, 50\,fps.
MPI-INF-3DHP: S1--S8 with eight cameras for training; test set TS1--TS6 with the
official \texttt{univ\_annot3} annotations and valid frames. 3DPW: official split, 30\,fps, the 17 joints are
regressed from SMPL, so we score only the limb joints, whose correspondence to the other datasets is exact. All inputs are
the ground-truth 2D projections with each dataset's intrinsics.

\paragraph{Protocol.} N-MPJPE: both poses are centered on the mid-hip; the prediction is scaled by the least-squares
optimal factor per frame; the error is averaged over the 12 limb joints (hips, knees, ankles, shoulders, elbows, wrists).
This removes the global scale, which a monocular lifter cannot know, and the head, neck and spine, whose definitions
differ between datasets. \Cref{tab:s_poseaug} additionally reports MPJPE without scale alignment and PCK@150\,mm/AUC on
the same joints.

\paragraph{Baselines.} All six are trained from their public code with their own optimizer, schedule, loss and batch size.
Windows are made causal by predicting the last frame of the window: VideoPose3D (243 frames, 1024 channels),
NanoHTNet (243 frames, 9 kept frames, 240 channels), MotionAGFormer-XS (27 frames, 12 layers, 64 channels), PoseMamba-S
(243 frames), GraphMLP (single frame, width 512) and SimpleBaseline (single frame). Each is trained three times: official
recipe, + bone-length augmentation, + full augmentation (bone length, virtual cameras, 2D noise); for the baselines half
of every batch is replaced by its virtual view. The scaled-down variants change only the width: GraphMLP 512$\to$128/64,
VideoPose3D 1024$\to$160/96 channels, NanoHTNet 240$\to$96/48 channels, MotionAGFormer 64$\to$32/16 channels.

\paragraph{GraphMLP-HV.} Width 128, three blocks (HV-Loop: one block, four passes), joint-mixing MLP
$17\!\to\!64\!\to\!17$, channel MLP $128\!\to\!256\!\to\!128$, official four-partition adjacency shared by all graph
convolutions. History: $h{=}8$ past frames; per-joint input features are the 2D offset to the current frame, the 2D
velocity, and the model's own past 3D prediction and 3D velocity (HV-Loop $h{=}1$: only the 2D features of one past
frame); a GRU with 64 channels shared over joints encodes them. Training: AdamW, learning rate $10^{-3}$, linear warm-up over
the first 1/30 of training and cosine decay, weight decay 0.01, 182k steps; a batch holds 32 clips of 8 consecutive
frames, each used in its original and in one virtual view; bone-length augmentation with probability 0.8; left--right
flip augmentation; with probability 0.2 a clip is trained without history; loss = 3D position loss after every block +
forecast loss for $k{=}1,2$ frames.

\paragraph{Online adaptation.} Prequential: frames are predicted first and scored; then, every 8 frames, one Adam step
is taken on a buffer of the last 32 frames (every 4th frame) of all synchronized views. All parameters are adapted.
Carry-over: learning rate $3\times10^{-4}$, anchor $\lambda{=}1$, parameters carried from one video to the next in a
fixed order. Reset (per video): learning rate $10^{-4}$, anchor 1, re-initialized at the start of
every video. Loss weights: reprojection 1, bone-length coefficient of variation 0.1, cross-view consistency 3. On
Human3.6M we use the 10 four-view test takes; on OccLift all 122 two-view takes. Flip verification (threshold 0.05 with
the knee rule) is applied after prediction and never feeds back into the adaptation.

\paragraph{Selection of hyperparameters.} The adaptation hyperparameters (learning rates, anchor, loss weights, buffer,
flip threshold) and the virtual-view configuration were chosen once, on an earlier GraphMLP-HV variant, using the
Human3.6M and OccLift streams, and then kept fixed for all models and seeds. 3DPW and 3DHP (\cref{sec:s_pv}) were not
used for any choice. The augmentation parameters (camera distribution, noise level) were set by comparing a few
settings on the cross-dataset matrix with earlier variants.

\paragraph{CPU timing.} One exclusive node (AMD EPYC 7763), one thread, PyTorch eager mode, no compilation. We run the
whole online loop on the longest OccLift test take (two views, 647 frames each) with a model trained on 3DHP, and report
the mean per-frame inference time (one view, including test-time flip) and the median update time (one step on 8 frames
$\times$ 2 views) divided by 8. All timings in \cref{tab:cost,tab:s_cost,tab:s_scaling} come from the same
type of node.

\section{Augmentation}
\label{sec:s_aug}

\begin{table}[t]
\centering\small
\caption{ID / XD N-MPJPE (mm) of the six lifters with their official recipe, with bone-length augmentation and with our
full augmentation (numbers behind \cref{fig:arrows}).}
\label{tab:s_recipes}
\setlength{\tabcolsep}{3.5pt}
\begin{tabular}{lcccccc}
\toprule
 & \multicolumn{2}{c}{official} & \multicolumn{2}{c}{+ bone length} & \multicolumn{2}{c}{+ full (ours)} \\
\cmidrule(lr){2-3}\cmidrule(lr){4-5}\cmidrule(lr){6-7}
Model & ID & XD & ID & XD & ID & XD \\
\midrule
SimpleBaseline & 66.1 & 176.5 & 65.4 & 156.1 & 56.7 & 110.7 \\
VideoPose3D & 52.5 & 143.4 & 53.0 & 120.4 & 45.4 & 115.8 \\
NanoHTNet & 49.0 & 141.8 & 56.2 & 131.3 & 46.0 & 110.5 \\
MotionAGFormer & 57.3 & 155.6 & 52.9 & 116.2 & 50.1 & 95.4 \\
PoseMamba & 50.4 & 163.9 & 49.5 & 132.5 & 46.9 & 95.3 \\
GraphMLP & 40.3 & 125.2 & 41.7 & 104.7 & 38.7 & 88.0 \\
 
\bottomrule
\end{tabular}
\end{table}

\begin{table*}[t]
\centering\small
\caption{Comparison with PoseAug~\cite{gong2021poseaug} on the same backbone (SimpleBaseline) and the same 4$\times$4
protocol. PoseAug is trained with its official code (learned bone-angle, bone-length and rotation/translation augmentors,
official two-stage schedule). Control: the same PoseAug schedule and budget with the augmentor epochs replaced by
real-data epochs; RT only: PoseAug with only its learned rotation/translation (viewpoint) augmentor. Bottom: the control with our augmentation applied to its real batches, and PoseAug with our virtual cameras added to its real batches. XD by source: mean over the three other test sets. Right: Human3.6M$\to$3DHP, MPJPE
without scale alignment, PCK@150\,mm and AUC on the 12 limb joints.}
\label{tab:s_poseaug}
\setlength{\tabcolsep}{4.5pt}
\begin{tabular}{lcccccccccc}
\toprule
 & & & \multicolumn{4}{c}{XD by training set} & \multicolumn{3}{c}{Human3.6M$\to$3DHP} \\
\cmidrule(lr){4-7}\cmidrule(lr){8-10}
SimpleBaseline & ID & XD & H36M & 3DHP & 3DPW & OccLift & MPJPE$\downarrow$ & PCK$\uparrow$ & AUC$\uparrow$ \\
\midrule
official recipe & 66.1 & 176.5 & 126.3 & 120.9 & 158.6 & 300.2 & 111.2 & 78.1 & 42.2 \\
+ bone-length aug. & 65.4 & 156.1 & 102.3 & 107.6 & 149.3 & 265.0 & 107.0 & 81.3 & 46.5 \\
PoseAug recipe, no augmentor (control) & 64.5 & 166.5 & 92.7 & 107.0 & 153.2 & 313.1 & 99.9 & 81.6 & 47.1 \\
+ PoseAug, RT (viewpoint) only & 52.8 & 137.6 & 87.9 & 109.3 & 138.8 & 214.4 & 94.8 & 83.8 & 48.6 \\
+ PoseAug~\cite{gong2021poseaug} (official code) & 55.0 & 136.4 & 81.0 & 98.8 & 129.3 & 236.4 & 90.9 & 85.2 & 50.4 \\
+ our augmentation & 56.7 & 110.7 & 85.6 & 99.7 & 109.6 & 147.8 & 97.4 & 82.6 & 46.9 \\
\midrule control + our augmentation & 48.2 & 100.5 & 78.1 & 82.7 & 100.1 & 141.2 & 90.8 & 85.3 & 52.6 \\
PoseAug + our virtual cameras & -- & -- & 85.2 & 89.2 & 111.7 & -- & 88.7 & 85.6 & 51.9 \\
 
\bottomrule
\end{tabular}
\end{table*}

\paragraph{Recipes.} \Cref{tab:s_recipes} lists the numbers of \cref{fig:arrows}. Bone-length augmentation alone
lowers XD by 10--39\,mm; virtual cameras and 2D noise bring the total gain to 28--69\,mm, and in-domain error also
improves for every model.

\paragraph{Comparison with PoseAug.} \Cref{tab:s_poseaug} compares our fixed augmentation with the official
PoseAug~\cite{gong2021poseaug}, whose augmentors are learned adversarially, on the same backbone. PoseAug is better
in-domain (55.0 vs.\ 56.7) and when trained on Human3.6M, the setting it was designed for (Human3.6M$\to$3DHP: PCK 85.2
vs.\ 82.6). Averaged over the matrix, our augmentation lowers XD by a further 25.7\,mm (110.7 vs.\ 136.4), mostly when the
training set is small or has few cameras: trained on 3DPW (109.6 vs.\ 129.3) and on OccLift (147.8 vs.\ 236.4), PoseAug's
augmentors, which perturb the training poses locally, cannot create the viewpoints that are missing, whereas sampling
the camera does. PoseAug's own training schedule already accounts for 10\,mm of its gain (control: 166.5), so relative to its matched
control PoseAug lowers XD by 30.1\,mm, and most of that comes from its viewpoint augmentor (RT only: 137.6). Our
fixed camera sampling lowers XD by 65.8\,mm relative to the official recipe.

\paragraph{Our augmentation inside the PoseAug schedule.} Applied within PoseAug's schedule and budget in place of
its learned augmentors (bottom of \cref{tab:s_poseaug}, no discriminator), our augmentation is better than PoseAug on
every measure: in-domain error (48.2 vs.\ 55.0), XD (100.5 vs.\ 136.4), XD from each training set, and
Human3.6M$\to$3DHP (PCK 85.3 vs.\ 85.2, AUC 52.6 vs.\ 50.4). PoseAug's longer schedule also helps our augmentation
(110.7$\to$100.5), so at a matched schedule the gap to PoseAug widens to 35.9\,mm. Adding our virtual cameras to PoseAug's real
batches lowers XD from 3DHP (89.2 vs.\ 98.8) and 3DPW (111.7 vs.\ 129.3) but not from Human3.6M (85.2 vs.\ 81.0),
and in each case remains behind the control with our augmentation (82.7, 100.1, 78.1). Trained on OccLift, this
combination diverged (NaN) during adversarial training for all three seeds we tried, so its ID and XD are not
reported; the 3DPW model uses seed 1 for the same reason (seed 0 diverged).

\begin{figure}[t]
\centering
\includegraphics[width=\linewidth]{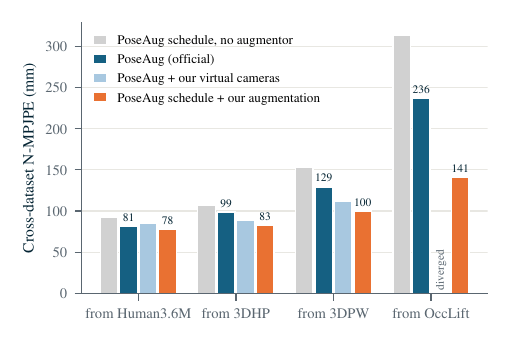}
\caption{Cross-dataset error of SimpleBaseline by training set (mean over the three other test sets), PoseAug vs.\ our
augmentation within the same PoseAug schedule (\cref{tab:s_poseaug}). PoseAug with our virtual cameras diverged when
trained on OccLift.}
\label{fig:s_poseaug}
\end{figure}

\Cref{fig:s_poseaug} shows the same comparison by training set: under the same schedule, the gap between PoseAug and our
augmentation grows as the training set offers fewer viewpoints, from 2.9\,mm (Human3.6M) to 95.2\,mm (OccLift).

\begin{table}[t]
\centering\small
\caption{Augmentation ablation. Left: the final GraphMLP-HV (mean over 2 training seeds). Right:
the earlier variant reported in \cref{sec:exp_aug} (mean over 2--3 seeds).}
\label{tab:s_augabl}
\setlength{\tabcolsep}{4pt}
\begin{tabular}{lcccc}
\toprule
 & \multicolumn{2}{c}{GraphMLP-HV} & \multicolumn{2}{c}{earlier variant} \\
\cmidrule(lr){2-3}\cmidrule(lr){4-5}
 & ID & XD & ID & XD \\
\midrule
full (GraphMLP-HV) & 38.1 & 85.5 & 39.1 & 86.6 \\
w/o virtual cameras & 42.8 & 109.1 & 43.7 & 112.5 \\
w/o 2D noise & 35.5 & 101.6 & 36.1 & 102.3 \\
w/o bone-length aug. & 36.9 & 103.4 & 36.8 & 103.4 \\
 
\bottomrule
\end{tabular}
\end{table}

\paragraph{Ablation.} \Cref{tab:s_augabl} removes one component at a time from the final GraphMLP-HV. Every component
matters: without virtual cameras XD rises by 23.6\,mm (85.5$\to$109.1), without 2D noise by 16.1 and without bone-length
augmentation by 17.9\,mm. The ranking and the size of the effects agree with the earlier variant of \cref{sec:exp_aug}
(+25.9, +15.7, +16.8\,mm). Without virtual cameras the in-domain error also rises, while
without 2D noise or bone-length augmentation it falls slightly: both trade a little in-domain accuracy for robustness.

\section{Model size}
\label{sec:s_scale}

\begin{table*}[t]
\centering\footnotesize
\caption{Full 4$\times$4 matrices (N-MPJPE, mm; all with our augmentation; in-domain cells in italics). Rows: training
set; columns: test set (H: Human3.6M, D: 3DHP, W: 3DPW, O: OccLift). GraphMLP-HV models: mean over 2 training seeds.}
\label{tab:s_matrices}
\setlength{\tabcolsep}{2.2pt}
\begin{tabular}{lcccccccccccccccc|cc}
\toprule
 & \multicolumn{4}{c}{train Human3.6M} & \multicolumn{4}{c}{train 3DHP} & \multicolumn{4}{c}{train 3DPW} & \multicolumn{4}{c|}{train OccLift} & & \\
\cmidrule(lr){2-5}\cmidrule(lr){6-9}\cmidrule(lr){10-13}\cmidrule(lr){14-17}
Model & H & D & W & O & H & D & W & O & H & D & W & O & H & D & W & O & ID & XD \\
\midrule
SimpleBaseline & \textit{55.3} & 94.3 & 91.0 & 71.4 & 81.8 & \textit{70.8} & 133.3 & 84.0 & 108.1 & 130.6 & \textit{68.8} & 90.1 & 156.3 & 173.1 & 114.0 & \textit{31.8} & 56.7 & 110.7 \\
VideoPose3D & \textit{39.0} & 83.9 & 82.5 & 70.6 & 70.1 & \textit{53.7} & 90.6 & 74.5 & 91.1 & 113.7 & \textit{61.7} & 91.5 & 209.6 & 277.2 & 133.9 & \textit{27.0} & 45.4 & 115.8 \\
\quad VideoPose3D-S (c160) & \textit{59.0} & 102.5 & 89.3 & 78.0 & 81.8 & \textit{78.6} & 117.6 & 98.6 & 104.3 & 133.5 & \textit{68.6} & 92.7 & 161.8 & 192.3 & 124.0 & \textit{35.9} & 60.6 & 114.7 \\
\quad VideoPose3D (c96) & \textit{68.3} & 112.0 & 98.6 & 91.4 & 96.4 & \textit{99.3} & 124.2 & 124.8 & 116.1 & 152.4 & \textit{77.1} & 106.3 & 168.7 & 193.2 & 125.6 & \textit{44.0} & 72.2 & 125.8 \\
NanoHTNet & \textit{35.6} & 84.4 & 80.2 & 75.4 & 66.6 & \textit{51.2} & 83.9 & 122.4 & 107.5 & 118.7 & \textit{71.3} & 93.5 & 169.0 & 192.9 & 131.7 & \textit{25.8} & 46.0 & 110.5 \\
\quad NanoHTNet (c96) & \textit{39.1} & 91.9 & 80.7 & 74.0 & 71.4 & \textit{58.2} & 91.0 & 143.8 & 104.6 & 121.0 & \textit{70.9} & 91.3 & 173.4 & 200.0 & 135.2 & \textit{26.3} & 48.6 & 114.9 \\
\quad NanoHTNet (c48) & \textit{42.9} & 101.2 & 86.5 & 72.6 & 70.0 & \textit{67.9} & 90.1 & 150.2 & 101.9 & 124.1 & \textit{75.4} & 89.2 & 171.3 & 197.2 & 133.0 & \textit{29.5} & 53.9 & 115.6 \\
MotionAGFormer & \textit{44.5} & 86.1 & 78.8 & 70.6 & 68.5 & \textit{59.7} & 97.1 & 77.0 & 89.1 & 105.7 & \textit{62.7} & 74.3 & 138.4 & 160.1 & 99.3 & \textit{33.7} & 50.1 & 95.4 \\
\quad MotionAGFormer (c32) & \textit{44.7} & 86.3 & 76.4 & 72.1 & 69.0 & \textit{61.5} & 99.2 & 82.9 & 83.5 & 102.0 & \textit{62.4} & 66.0 & 143.4 & 161.7 & 104.4 & \textit{33.8} & 50.6 & 95.6 \\
\quad MotionAGFormer (c16) & \textit{50.0} & 93.0 & 91.9 & 76.4 & 81.6 & \textit{68.0} & 110.8 & 75.2 & 90.1 & 110.8 & \textit{65.8} & 74.8 & 143.6 & 167.4 & 104.3 & \textit{35.9} & 54.9 & 101.6 \\
PoseMamba & \textit{36.4} & 84.9 & 76.8 & 55.2 & 60.4 & \textit{58.1} & 94.5 & 79.0 & 80.7 & 103.8 & \textit{57.5} & 62.0 & 146.2 & 180.9 & 119.8 & \textit{35.6} & 46.9 & 95.3 \\
GraphMLP & \textit{35.7} & 69.0 & 74.3 & 70.2 & 71.0 & \textit{40.7} & 85.1 & 65.0 & 86.2 & 97.5 & \textit{56.2} & 63.6 & 137.0 & 147.1 & 90.5 & \textit{22.3} & 38.7 & 88.0 \\
\quad GraphMLP-S (w128) & \textit{37.6} & 72.5 & 73.0 & 74.4 & 69.1 & \textit{45.5} & 88.4 & 68.1 & 85.6 & 101.6 & \textit{54.7} & 69.1 & 141.1 & 147.2 & 91.2 & \textit{23.0} & 40.2 & 90.1 \\
\quad GraphMLP (w64) & \textit{40.1} & 75.4 & 79.1 & 81.9 & 70.0 & \textit{49.9} & 93.8 & 74.4 & 93.1 & 103.4 & \textit{54.4} & 75.7 & 138.1 & 144.6 & 89.4 & \textit{24.2} & 42.2 & 93.2 \\
GraphMLP-HV & \textit{33.5} & 68.1 & 68.9 & 63.8 & 73.6 & \textit{39.5} & 90.9 & 64.6 & 81.3 & 91.6 & \textit{57.5} & 63.4 & 128.2 & 141.1 & 90.1 & \textit{22.0} & 38.1 & 85.5 \\
GraphMLP-HV-Loop & \textit{34.3} & 69.3 & 73.4 & 67.6 & 71.0 & \textit{41.7} & 85.7 & 65.1 & 84.8 & 92.6 & \textit{56.6} & 61.0 & 127.0 & 141.5 & 89.4 & \textit{21.0} & 38.4 & 85.7 \\
HV-Loop, $h{=}1$ & \textit{35.9} & 71.0 & 71.2 & 62.2 & 71.5 & \textit{44.4} & 85.7 & 64.2 & 89.6 & 99.1 & \textit{57.9} & 72.7 & 133.9 & 146.4 & 91.6 & \textit{22.2} & 40.1 & 88.3 \\
 
\bottomrule
\end{tabular}
\end{table*}

\begin{table}[t]
\centering\small
\caption{Scaling down two more lifters (width only). Online: mean over 3 sources, with flip verification; reset /
carry. MACs per frame, one view.}
\label{tab:s_scaling}
\setlength{\tabcolsep}{2.6pt}
\resizebox{\linewidth}{!}{%
\begin{tabular}{lrrcccccc}
\toprule
 & & & & & \multicolumn{2}{c}{H36M} & \multicolumn{2}{c}{OccLift} \\
\cmidrule(lr){6-7}\cmidrule(lr){8-9}
Model & Params & MACs & ID & XD & reset & carry & reset & carry \\
\midrule
NanoHTNet & 2.49M & 29.0M & 46.0 & 110.5 & 76.6 & 72.3 & 55.7 & 51.7 \\
\quad c96 & 0.64M & 8.1M & 48.6 & 114.9 & 79.5 & 74.8 & 62.9 & 57.6 \\
\quad c48 & 0.30M & 4.1M & 53.9 & 115.6 & 81.3 & 73.5 & 71.1 & 79.9 \\
MotionAGFormer & 2.24M & 1077.2M & 50.1 & 95.4 & 81.8 & 76.9 & 55.1 & 47.0 \\
\quad c32 & 0.58M & 296.4M & 50.6 & 95.6 & 80.7 & 73.3 & 52.2 & 41.7 \\
\quad c16 & 0.16M & 92.1M & 54.9 & 101.6 & 78.3 & 66.5 & 56.3 & 44.0 \\
 
\bottomrule
\end{tabular}}
\end{table}

\paragraph{Full matrices.} \Cref{tab:s_matrices} gives every cell. The hardest direction for all models is training on
OccLift (one activity, two fixed cameras) and testing elsewhere (90--277\,mm); after our augmentation it is the only source
from which XD remains above 100\,mm for every model. Shrinking GraphMLP and VideoPose3D degrades the in-domain cells
more than the cross-dataset ones, some of which even improve.

\paragraph{NanoHTNet and MotionAGFormer.} \Cref{tab:s_scaling} applies the same width reduction to two more lifters.
NanoHTNet is already compact (2.49M); at 0.64M (c96) XD rises by 4.4\,mm and at 0.30M (c48) by 5.1\,mm, and the smallest
version adapts worse than without carry-over on OccLift (79.9 vs.\ 71.1 reset), \ie it drifts. NanoHTNet cannot be made
much smaller: its attention heads require the channel count to be a multiple of 48. MotionAGFormer follows
GraphMLP and VideoPose3D: at 0.58M (3.9$\times$ fewer parameters) its XD is unchanged (95.6 vs.\ 95.4) and it adapts
better online (carry 73.3 vs.\ 76.9 on Human3.6M, 41.7 vs.\ 47.0 on OccLift), while its update on one CPU thread is
1.9$\times$ cheaper (348 vs.\ 656\,ms per frame, \cref{tab:s_cost}); at 0.16M XD rises by 6.2\,mm, but online it is
still better than the full model (66.5 and 44.0). Of the four lifters we scale down, three keep their cross-dataset
accuracy at about half a million parameters (NanoHTNet loses 4--5\,mm), and after online adaptation every small
version is within 7\,mm of the full model or better.

\begin{figure*}[t]
\centering
\includegraphics[width=\linewidth]{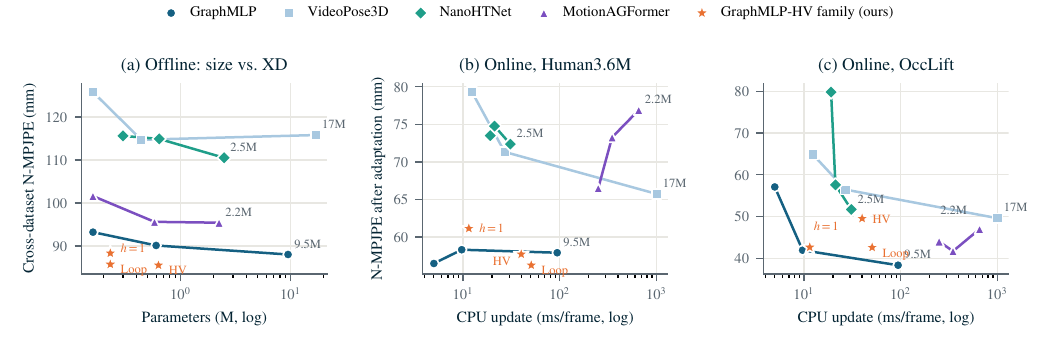}
\caption{Size and cost vs.\ error for the four lifters we scale down (lines connect the widths of one model; the
full-size model is labelled) and the GraphMLP-HV family. (a) Parameters vs.\ cross-dataset error (\cref{tab:s_matrices}).
(b, c) CPU update time per frame (\cref{tab:s_cost}) vs.\ error after carry-over adaptation, mean over 3 sources with
flip verification (\cref{tab:s_persource}). Log $x$-axes; lower is better.}
\label{fig:s_scaling}
\end{figure*}

\paragraph{At a glance.} \Cref{fig:s_scaling} puts size, CPU cost and error in one plot. Offline (a), the curves are
nearly flat from about half a million parameters upward, and GraphMLP-HV and GraphMLP-HV-Loop have the lowest
cross-dataset error of all models (85.5 and 85.7\,mm) at 0.63M and 0.23M. Online (b, c), the versions with about half a million
parameters lose at most 7\,mm and MotionAGFormer even gains, while the update time falls by up to 37$\times$; GraphMLP-HV-Loop has the lowest error on
Human3.6M (56.2\,mm at 51\,ms per frame), and on OccLift both HV-Loop models are within 4.3\,mm of the best model
(GraphMLP, 94\,ms) at 11.5\,ms per frame for $h{=}1$.

\section{Online adaptation}
\label{sec:s_tta}

\begin{table*}[t]
\centering\small
\caption{Online adaptation by source dataset (no update / carry, with flip verification). \Cref{tab:tta} reports the
mean of each triple.}
\label{tab:s_persource}
\setlength{\tabcolsep}{4pt}
\begin{tabular}{lcccccc}
\toprule
 & \multicolumn{3}{c}{target Human3.6M, trained on} & \multicolumn{3}{c}{target OccLift, trained on} \\
\cmidrule(lr){2-4}\cmidrule(lr){5-7}
Model & 3DHP & 3DPW & OccLift & Human3.6M & 3DHP & 3DPW \\
\midrule
SimpleBaseline & 77.8/62.7 & 107.4/81.6 & 153.1/124.6 & 67.5/56.8 & 79.1/55.4 & 83.6/59.4 \\
GraphMLP & 67.1/41.8 & 84.3/49.4 & 128.2/82.5 & 67.8/41.6 & 63.6/40.8 & 60.2/32.6 \\
GraphMLP-S & 65.3/40.7 & 84.3/45.7 & 131.6/88.5 & 71.5/55.1 & 64.7/37.5 & 65.0/33.2 \\
GraphMLP (w64) & 66.8/43.2 & 92.0/51.0 & 131.6/75.2 & 77.1/70.6 & 73.1/57.1 & 71.3/43.6 \\
VideoPose3D & 70.7/42.9 & 88.6/52.4 & 194.9/101.9 & 67.9/58.2 & 64.9/43.2 & 89.8/47.4 \\
VideoPose3D-S & 80.6/53.2 & 104.6/59.0 & 158.7/101.8 & 74.5/55.4 & 94.0/58.4 & 85.0/55.6 \\
VideoPose3D (c96) & 95.9/62.0 & 118.7/66.8 & 167.1/109.1 & 88.3/67.2 & 124.1/65.0 & 97.8/62.4 \\
NanoHTNet & 67.5/39.2 & 103.9/58.4 & 160.9/119.5 & 73.2/56.2 & 128.8/52.6 & 91.4/46.3 \\
NanoHTNet (c96) & 71.6/42.5 & 101.3/59.7 & 164.7/122.1 & 69.7/67.7 & 160.7/57.9 & 88.5/47.2 \\
NanoHTNet (c48) & 69.7/47.1 & 97.8/61.3 & 161.9/112.1 & 70.3/80.6 & 168.9/100.4 & 87.0/58.5 \\
MotionAGFormer & 69.7/55.7 & 91.1/63.7 & 136.4/111.3 & 68.6/50.3 & 73.8/46.2 & 66.6/44.5 \\
MotionAGFormer (c32) & 69.6/51.9 & 83.3/61.7 & 141.1/106.2 & 69.1/49.2 & 93.2/40.4 & 61.2/35.5 \\
MotionAGFormer (c16) & 82.3/50.3 & 90.0/59.1 & 144.1/90.1 & 75.0/46.0 & 67.6/41.7 & 68.5/44.4 \\
PoseMamba & 61.4/42.6 & 77.3/49.2 & 145.9/84.1 & 53.5/39.7 & 73.6/50.2 & 56.9/34.5 \\
GraphMLP-HV & 68.7/39.0 & 79.1/48.0 & 121.9/86.1 & 62.0/75.7 & 60.9/36.8 & 58.5/36.1 \\
GraphMLP-HV-Loop & 66.3/37.9 & 82.5/46.7 & 120.4/84.1 & 64.9/53.6 & 60.7/38.9 & 57.5/35.3 \\
HV-Loop, $h{=}1$ & 67.1/40.2 & 88.7/50.5 & 129.0/92.7 & 61.8/55.9 & 60.3/35.5 & 70.4/36.5 \\
 
\bottomrule
\end{tabular}
\end{table*}

\begin{figure*}[t]
\centering
\includegraphics[width=\linewidth]{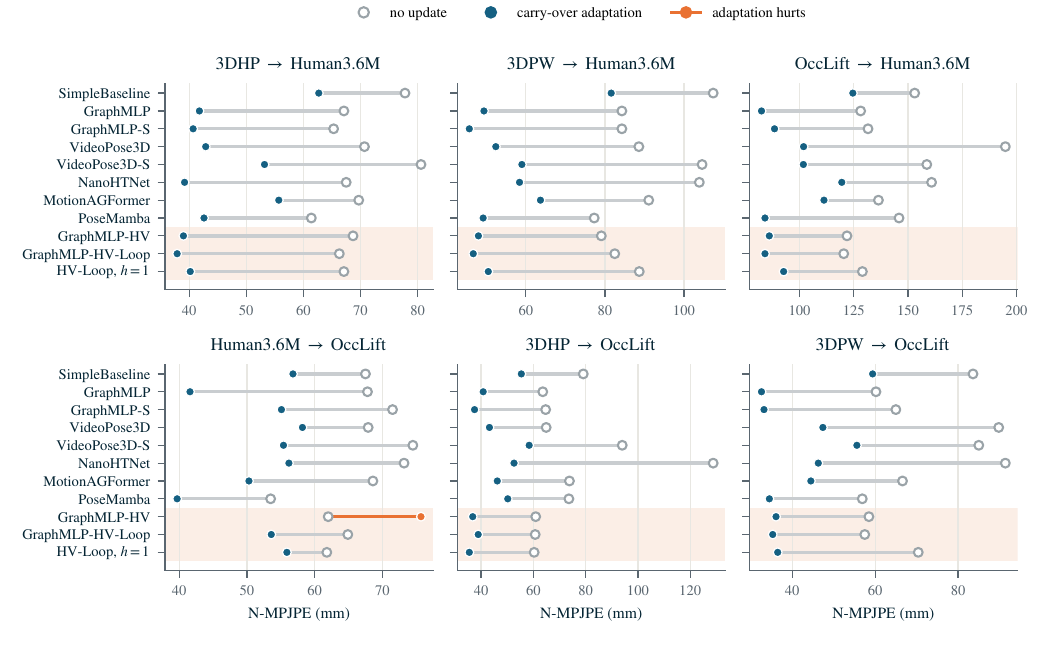}
\caption{Online adaptation by source--target pair (N-MPJPE, mm, with flip verification): no update (open circle) vs.\
carry-over adaptation (filled). Shaded: our models. Same numbers as \cref{tab:s_persource}.}
\label{fig:s_persource}
\end{figure*}

\paragraph{By source.} \Cref{tab:s_persource} splits the online results of \cref{tab:tta} by training set.
Carry-over adaptation improves all 42 source--target pairs of the seven public lifters of \cref{tab:tta} and
all 12 of the two GraphMLP-HV-Loop models. The only exception is GraphMLP-HV trained on Human3.6M and adapted on OccLift
(62.0$\to$75.7\,mm): this single pair causes its lag on
OccLift in \cref{tab:tta}; from 3DHP and 3DPW it reaches 36.8 and 36.1\,mm, on par with the best models. The
weight-shared GraphMLP-HV-Loop does not show it (64.9$\to$53.6). Adapting from OccLift to Human3.6M is the hardest
direction for every model (75--122\,mm after adaptation), because OccLift contains a single activity.
SimpleBaseline, which is not adapted in \cref{tab:tta}, is included here for completeness: carry-over adaptation also
improves all six of its pairs (Human3.6M 112.8$\to$89.6, OccLift 76.7$\to$57.2\,mm on average), but it stays far
behind the other lifters, consistent with its weaker offline transfer. \Cref{fig:s_persource} shows all 66 pairs; the only one that adaptation makes worse is marked in orange.

\begin{table}[t]
\centering\small
\caption{Skeleton adjacency during adaptation (reset / carry, mean over 3 sources, with flip verification).
$^\ast$GraphMLP-S trained with the GraphMLP-HV recipe (not the model of \cref{tab:tta}).}
\label{tab:s_adjacency}
\setlength{\tabcolsep}{2.5pt}
\resizebox{\linewidth}{!}{%
\begin{tabular}{llcccc}
\toprule
 & & \multicolumn{2}{c}{H36M} & \multicolumn{2}{c}{OccLift} \\
\cmidrule(lr){3-4}\cmidrule(lr){5-6}
Model & adjacency & reset & carry & reset & carry \\
\midrule
GraphMLP & adaptable (shared) & 60.8 & 57.9 & 52.0 & 38.4 \\
 & frozen & 63.6 & 61.2 & 52.2 & 44.3 \\
GraphMLP-S & adaptable (shared) & 62.0 & 58.3 & 54.5 & 41.9 \\
 & frozen & 67.6 & 62.3 & 56.2 & 52.1 \\
GraphMLP-S, HV recipe$^\ast$ & adaptable (shared) & 67.7 & 64.7 & 54.0 & 47.1 \\
 & adaptable (per layer) & 67.6 & 64.7 & 53.5 & 53.4 \\
 & frozen & 78.4 & 75.0 & 56.7 & 56.7 \\
MotionAGFormer & fixed tensor (official) & 81.8 & 76.9 & 55.1 & 47.0 \\
 & adaptable (shared) & 81.6 & 76.8 & 54.9 & 46.9 \\
GraphMLP-HV & shared + history grad. & 63.0 & 57.7 & 49.8 & 49.6 \\
 & shared & 67.5 & 63.9 & 51.0 & 50.6 \\
 & per layer + history grad. & 62.7 & 57.5 & 49.1 & 54.0 \\
 & per layer & 67.4 & 64.1 & 50.4 & 53.6 \\
 & frozen + history grad. & 71.4 & 68.6 & 51.7 & 56.9 \\
 & frozen & 75.2 & 73.4 & 53.3 & 56.8 \\
 
\bottomrule
\end{tabular}}
\end{table}

\paragraph{Adjacency.} \Cref{tab:s_adjacency} gives the full adjacency study. Freezing the shared adjacency costs every
GraphMLP model 3--16\,mm after carry-over. Per-layer copies adapt as well as one shared tensor on Human3.6M but much worse
on OccLift (53.4 vs.\ 47.1 for the GraphMLP-S trained with the HV recipe; 54.0 vs.\ 49.6 for GraphMLP-HV): with only
two short views per take, a single shared adjacency is the better-constrained parameter. For GraphMLP-HV the two effects add up: starting from a frozen adjacency without
history gradients (carry 73.4 / 56.8 on Human3.6M / OccLift), adapting the shared adjacency gives 63.9 / 50.6, and
letting gradients flow through the 3D history gives 57.7 / 49.6; history gradients alone give 68.6 / 56.9. The
adjacency thus accounts for most of the gain on OccLift and history gradients for a further 6\,mm on Human3.6M. MotionAGFormer is unaffected
by making its spatial adjacency adaptable ($\pm$0.1\,mm), presumably because its attention branches dominate.

\begin{table*}[t]
\centering\small
\caption{Flip verification: raw prediction, with training-free flip verification (as in \cref{sec:exp_tta}) and with an
oracle that picks the best flip candidate per limb using the ground truth (upper bound). Mean over 3 sources.}
\label{tab:s_flip}
\setlength{\tabcolsep}{4pt}
\begin{tabular}{lcccccccccccc}
\toprule
 & \multicolumn{6}{c}{Human3.6M} & \multicolumn{6}{c}{OccLift} \\
\cmidrule(lr){2-7}\cmidrule(lr){8-13}
 & \multicolumn{3}{c}{no update} & \multicolumn{3}{c}{carry} & \multicolumn{3}{c}{no update} & \multicolumn{3}{c}{carry} \\
\cmidrule(lr){2-4}\cmidrule(lr){5-7}\cmidrule(lr){8-10}\cmidrule(lr){11-13}
Model & raw & verified & oracle & raw & verified & oracle & raw & verified & oracle & raw & verified & oracle \\
\midrule
SimpleBaseline & 116.9 & 112.8 & 100.4 & 94.6 & 89.6 & 80.6 & 81.8 & 76.7 & 70.6 & 60.2 & 57.2 & 52.7 \\
GraphMLP & 99.3 & 93.2 & 83.0 & 61.5 & 57.9 & 52.1 & 66.2 & 63.9 & 57.6 & 39.0 & 38.4 & 35.2 \\
GraphMLP-S & 99.4 & 93.7 & 83.6 & 61.6 & 58.3 & 53.0 & 70.5 & 67.1 & 59.8 & 42.7 & 41.9 & 38.2 \\
VideoPose3D & 123.9 & 118.1 & 107.8 & 68.1 & 65.7 & 60.0 & 78.9 & 74.2 & 68.5 & 50.9 & 49.6 & 45.4 \\
VideoPose3D-S & 119.1 & 114.6 & 105.4 & 74.6 & 71.3 & 65.6 & 89.7 & 84.5 & 78.5 & 57.8 & 56.5 & 52.4 \\
NanoHTNet & 118.5 & 110.8 & 99.6 & 77.3 & 72.3 & 65.2 & 97.2 & 97.8 & 84.5 & 52.7 & 51.7 & 46.5 \\
MotionAGFormer & 103.3 & 99.1 & 87.4 & 80.9 & 76.9 & 70.2 & 73.9 & 69.7 & 61.9 & 49.2 & 47.0 & 42.2 \\
PoseMamba & 99.1 & 94.9 & 83.9 & 61.1 & 58.7 & 53.7 & 65.4 & 61.3 & 54.8 & 42.3 & 41.5 & 37.0 \\
GraphMLP-HV & 96.4 & 89.9 & 79.7 & 61.9 & 57.7 & 52.0 & 63.9 & 60.5 & 52.9 & 50.9 & 49.6 & 44.9 \\
GraphMLP-HV-Loop & 95.7 & 89.7 & 78.4 & 60.0 & 56.2 & 51.0 & 64.5 & 61.0 & 53.3 & 44.1 & 42.6 & 38.9 \\
HV-Loop, $h{=}1$ & 100.1 & 95.0 & 83.4 & 65.1 & 61.1 & 55.6 & 66.3 & 64.1 & 57.0 & 43.8 & 42.6 & 39.1 \\
 
\bottomrule
\end{tabular}
\end{table*}

\paragraph{Flip verification.} \Cref{tab:s_flip} shows that verification lowers the error on Human3.6M by 4--8\,mm
without adaptation, about a third of the oracle's headroom, and by 2--5\,mm after carry-over; on OccLift (two views) by
up to 8\,mm without and 1--2\,mm after adaptation. Adaptation removes most flips by itself, so the two are complementary
but adaptation dominates. Verification never hurts by more than 0.6\,mm.

\begin{table}[t]
\centering\small
\caption{Cost of online adaptation per frame (two views, one EPYC 7763 thread; one update every 8 frames). Top:
published online adaptation methods for image-based mesh recovery, as reported in~\cite{wen2026robust} for 160 frames on an
RTX 3080Ti GPU (including the image backbone, so not directly comparable).}
\label{tab:s_cost}
\setlength{\tabcolsep}{4pt}
\resizebox{\linewidth}{!}{%
\begin{tabular}{lcrrr}
\toprule
Method & Device & Params & ms / update & ms / frame \\
\midrule
BOA~\cite{guan2021bilevel}        & GPU & -- & -- & 160 \\
DynaBOA~\cite{guan2022out}        & GPU & -- & -- & 386 \\
CycleAdapt~\cite{nam2023cyclic}   & GPU & -- & -- & 38 \\
OTTPA~\cite{wen2026robust}        & GPU & -- & -- & 43 \\
\midrule
GraphMLP                          & CPU & 9.49M  & 754  & 94.2 \\
GraphMLP-S (w128)                 & CPU & 0.60M  & 77   & 9.7 \\
GraphMLP (w64)                    & CPU & 0.16M  & 40   & 5.0 \\
VideoPose3D                       & CPU & 16.95M & 8044 & 1005.5 \\
VideoPose3D-S (c160)              & CPU & 0.44M  & 215  & 26.9 \\
VideoPose3D (c96)                 & CPU & 0.16M  & 99   & 12.4 \\
NanoHTNet                         & CPU & 2.49M  & 248  & 30.9 \\
\quad c96                         & CPU & 0.64M  & 170  & 21.2 \\
\quad c48                         & CPU & 0.30M  & 153  & 19.1 \\
MotionAGFormer                    & CPU & 2.24M  & 5245 & 655.6 \\
\quad c32                         & CPU & 0.58M  & 2783 & 347.9 \\
\quad c16                         & CPU & 0.16M  & 2002 & 250.2 \\
GraphMLP-HV                       & CPU & 0.63M  & 320  & 40.0 \\
\quad w/o history gradient        & CPU & 0.63M  & 166  & 20.8 \\
GraphMLP-HV-Loop                  & CPU & 0.23M  & 406  & 50.8 \\
HV-Loop, $h{=}1$                  & CPU & 0.23M  & 92   & 11.5 \\
\bottomrule
\end{tabular}}
\end{table}

\paragraph{Cost.} \Cref{tab:s_cost} lists the update cost of all models, including the per-update time and the
scaled-down NanoHTNet and MotionAGFormer. These were timed in a separate run on the same type of node; GraphMLP-S and
NanoHTNet, re-timed in that run as references, agree with \cref{tab:cost} within 0.2 and 0.3\,ms per frame.

\section{One camera: virtual views}
\label{sec:s_pv}

\begin{table*}[t]
\centering\small
\caption{Online adaptation with one camera (raw predictions, no flip verification; mean over 3 sources; carry). 1 real:
reprojection and bone loss only; + 1 virtual (0$^\circ$): the prediction re-rendered at the real camera position and
lifted again; + 3 virtual: re-rendered at azimuths 90$^\circ$, 180$^\circ$ and 270$^\circ$.}
\label{tab:s_pv_single}
\setlength{\tabcolsep}{5pt}
\begin{tabular}{lcccccccc}
\toprule
 & \multicolumn{4}{c}{3DPW} & \multicolumn{4}{c}{3DHP} \\
\cmidrule(lr){2-5}\cmidrule(lr){6-9}
Model & none & 1 real & + 1 virtual (0$^\circ$) & + 3 virtual & none & 1 real & + 1 virtual (0$^\circ$) & + 3 virtual \\
\midrule
GraphMLP-HV & 83.3 & 79.0 & 73.7 & 70.1 & 100.3 & 97.9 & 98.2 & 95.9 \\
GraphMLP & 83.3 & 74.5 & 73.3 & 66.1 & 104.5 & 107.7 & 109.6 & 99.5 \\
GraphMLP-S & 84.2 & 72.6 & 70.4 & 67.6 & 107.1 & 109.7 & 110.9 & 102.5 \\
VideoPose3D-S & 110.3 & 99.8 & 99.0 & 91.2 & 142.8 & 136.1 & 139.5 & 137.0 \\
PoseMamba & 97.0 & 98.8 & 104.9 & 91.0 & 123.2 & 130.5 & 135.4 & 124.7 \\
 
\bottomrule
\end{tabular}
\end{table*}

\begin{table*}[t]
\centering\small
\caption{Real vs.\ virtual views on the multi-view targets, scored on one view (raw, carry; mean over 3 sources).
2 real is scored on both views; its no-update error on both views is 92.4/63.9 (GraphMLP-HV) and 96.5/70.5 (GraphMLP-S).}
\label{tab:s_pv_multi}
\setlength{\tabcolsep}{4.5pt}
\begin{tabular}{lcccccccccc}
\toprule
 & \multicolumn{5}{c}{Human3.6M} & \multicolumn{5}{c}{OccLift} \\
\cmidrule(lr){2-6}\cmidrule(lr){7-11}
Model & none & 1 real & + 1 virt.\ (0$^\circ$) & + 3 virt. & 2 real & none & 1 real & + 1 virt.\ (0$^\circ$) & + 3 virt. & 2 real \\
\midrule
GraphMLP-HV & 95.4 & 88.6 & 83.7 & 82.7 & 59.3 & 62.8 & 59.2 & 64.7 & 49.0 & 50.9 \\
GraphMLP-S & 97.0 & 89.7 & 87.4 & 83.2 & 58.6 & 69.7 & 59.4 & 63.5 & 48.5 & 42.7 \\
 
\bottomrule
\end{tabular}
\end{table*}

\paragraph{Results.} With one camera, reprojection alone (1 real) helps on 3DPW for four of five models but hurts on 3DHP
for three of five, because it cannot resolve depth (\cref{tab:s_pv_single}). A single virtual view at the real camera
position (a project-and-relift cycle) is unreliable: it helps GraphMLP-HV on 3DPW but hurts PoseMamba on both targets and
GraphMLP-HV on OccLift. Three virtual views at other azimuths are the most reliable choice: on 3DPW they lower the error of
all five lifters by 6--19\,mm; on 3DHP, whose test videos have only sparsely labeled frames, the gains are at most
6\,mm and PoseMamba is 1.5\,mm worse than without adaptation. On the multi-view targets (\cref{tab:s_pv_multi}), one real
plus three virtual views reaches about the same gain as two real views on OccLift for GraphMLP-HV ($-13.8$ vs.\
$-13.0$\,mm relative to the respective no-update error) and 36--38\% of it on Human3.6M.

\section{Velocity heads on other lifters}
\label{sec:s_vel}

\begin{table}[t]
\centering\small
\caption{Short-horizon forecasting, all 16 cells. Pose: error at $t$; forecast at $t{+}1$ and $t{+}2$ frames by the
velocity head (head), by holding $\mathbf{P}_t$ (hold) and by constant-velocity extrapolation from $\mathbf{P}_{t-1}$
(c.v.). Baselines are scored on every 5th frame.}
\label{tab:s_velocity}
\setlength{\tabcolsep}{2.8pt}
\begin{tabular}{lccccccc}
\toprule
 & & \multicolumn{3}{c}{$t{+}1$} & \multicolumn{3}{c}{$t{+}2$} \\
\cmidrule(lr){3-5}\cmidrule(lr){6-8}
Model & pose & head & hold & c.v. & head & hold & c.v. \\
\midrule
GraphMLP-HV & 73.6 & 74.4 & 74.7 & 74.8 & 75.5 & 77.0 & 76.5 \\
VideoPose3D & 96.9 & 99.4 & 99.3 & 98.3 & 101.3 & 101.5 & 98.8 \\
NanoHTNet & 93.6 & 95.2 & 95.4 & 94.8 & 96.4 & 97.5 & 95.6 \\
MotionAGFormer & 82.3 & 81.4 & 83.9 & 83.0 & 82.3 & 86.1 & 83.7 \\
PoseMamba & 81.1 & 82.6 & 83.1 & 82.5 & 83.8 & 85.3 & 83.3 \\
 
\bottomrule
\end{tabular}
\end{table}

\paragraph{Setup.} We add to each baseline a velocity head that is a copy of its own pose head, applied to the same
features, with its last layer zero-initialized, and train it with the baseline's own recipe plus the forecast loss of
GraphMLP-HV ($\mathbf{P}_t + k\,\Delta t\,\mathbf{V}_t$ supervised with the ground truth at $t{+}k$, $k{=}1,2$); the
velocity is per second, so it transfers across frame rates. The checkpoints of the pose models are otherwise unchanged.

\paragraph{Results.} \Cref{tab:s_velocity}: the head of GraphMLP-HV beats both holding and constant-velocity
extrapolation at both horizons (2 frames: 75.5 vs.\ 77.0 and 76.5\,mm). The heads of VideoPose3D and NanoHTNet beat
holding the pose at $t{+}2$ but not constant-velocity extrapolation, whose finite difference over their temporally
smooth predictions is already a good velocity estimate. GraphMLP-HV lifts every frame from its own 2D, so finite
differences of its predictions are noisier and a velocity learned from the history pays off. MotionAGFormer, whose 27-frame window gives it temporal context, also profits: its head beats both
holding and constant-velocity extrapolation (2 frames: 82.3 vs.\ 86.1 and 83.7\,mm), and training the head also lowers
its pose error (82.3 vs.\ 84.1\,mm without the head). PoseMamba behaves like VideoPose3D and NanoHTNet: its head
beats holding the pose (2 frames: 83.8 vs.\ 85.3\,mm) but not constant-velocity extrapolation (83.3), although
training the head again lowers its pose error (81.1 vs.\ 83.2\,mm).

\section{Detected 2D inputs}
\label{sec:s_det}

\begin{table}[t]
\centering\small
\caption{OccLift with ground-truth vs.\ detected 2D (HRNet-W48 keypoints, mapped to the 17-joint layout), no
adaptation. In-domain: trained on OccLift; XD: mean over the 3 other training sets.}
\label{tab:s_detector}
\setlength{\tabcolsep}{5pt}
\begin{tabular}{lcccc}
\toprule
 & \multicolumn{2}{c}{in-domain} & \multicolumn{2}{c}{XD} \\
\cmidrule(lr){2-3}\cmidrule(lr){4-5}
Model & GT 2D & detected & GT 2D & detected \\
\midrule
SimpleBaseline & 31.8 & 49.7 & 81.8 & 97.6 \\
VideoPose3D & 27.0 & 59.3 & 78.9 & 91.3 \\
NanoHTNet & 25.8 & 73.7 & 97.1 & 95.7 \\
MotionAGFormer & 33.7 & 59.6 & 74.0 & 86.9 \\
PoseMamba & 35.6 & 61.0 & 65.4 & 98.1 \\
GraphMLP & 22.3 & 59.7 & 66.3 & 80.1 \\
GraphMLP-HV & 22.0 & 58.8 & 63.9 & 79.7 \\
GraphMLP-HV-Loop & 21.0 & 59.7 & 64.6 & 79.9 \\
HV-Loop, $h{=}1$ & 22.2 & 64.1 & 66.4 & 80.3 \\
 
\bottomrule
\end{tabular}
\end{table}

\paragraph{Results.} With detected 2D (\cref{tab:s_detector}), the in-domain error of every model rises from 22--36\,mm
to about 50--74\,mm: the detector's systematic keypoint offsets (\eg the
ankle is defined differently from the motion-capture joint) dominate the error. The cross-dataset error rises less, since
it is already dominated by the domain gap. Training on detections of the target dataset, or adapting online from
detections, is left for future work. The GraphMLP-HV models behave like the public lifters (in-domain 21--22$\to$59--64\,mm).

\end{document}